\documentclass{midl}
\input{glyphtounicode}\pdfgentounicode=1
\pdfglyphtounicode{summationtext}{2211}\pdfglyphtounicode{summationdisplay}{2211}\pdfglyphtounicode{parenleftbig}{0028}\pdfglyphtounicode{parenrightbig}{0029}\pdfglyphtounicode{bracketleftbig}{005B}\pdfglyphtounicode{bracketrightbig}{005D}\pdfglyphtounicode{braceleftbig}{007B}\pdfglyphtounicode{bracerightbig}{007D}\pdfglyphtounicode{parenleftBig}{0028}\pdfglyphtounicode{parenrightBig}{0029}\pdfglyphtounicode{bracketleftBig}{005B}\pdfglyphtounicode{bracketrightBig}{005D}\pdfglyphtounicode{braceleftBig}{007B}\pdfglyphtounicode{bracerightBig}{007D}\pdfglyphtounicode{parenleftbigg}{0028}\pdfglyphtounicode{parenrightbigg}{0029}\pdfglyphtounicode{bracketleftbigg}{005B}\pdfglyphtounicode{bracketrightbigg}{005D}\pdfglyphtounicode{braceleftbigg}{007B}\pdfglyphtounicode{bracerightbigg}{007D}\pdfglyphtounicode{parenleftBigg}{0028}\pdfglyphtounicode{parenrightBigg}{0029}\pdfglyphtounicode{bracketleftBigg}{005B}\pdfglyphtounicode{bracketrightBigg}{005D}\pdfglyphtounicode{braceleftBigg}{007B}\pdfglyphtounicode{bracerightBigg}{007D}

\usepackage{booktabs}
\usepackage{xcolor}
\usepackage{siunitx}
\jmlrvolume{-- Under Review}
\jmlryear{2027}
\jmlrworkshop{Full Paper -- MIDL 2027 submission}
\editors{Under Review for MIDL 2027}

\newcommand{\lam}{\lambda_{\mathrm{adv}}}
\newcommand{\xdomHalf}{0.270\,$\pm$\,0.034}
\newcommand{\xdomOne}{0.258\,$\pm$\,0.012}
\newcommand{\xdomFour}{0.276\,$\pm$\,0.025}
\newcommand{\xdomEight}{0.269\,$\pm$\,0.023}
\newcommand{\xdomEffb}{0.298\,$\pm$\,0.010}

\title[DANN Can Silently Invert OOD Detection]{Domain-Adversarial Training Under Label
Shift Can Silently Invert Out-of-Distribution Detection}

\midlauthor{\Name{Duc-Vinh Tran} \Email{vinh.td225538@sis.hust.edu.vn}\\
 \Name{Quyet-Thang Huynh}\nametag{\thanks{Corresponding author}} \Email{thang.huynhquyet@hust.edu.vn}\\
 \addr School of Information and Communication Technology, Hanoi University of Science and Technology, Hanoi 100000, Vietnam}

\usepackage{placeins}

\begin{document}
\maketitle

\begin{abstract}
Domain-adversarial training (DANN) removes site and device shortcuts in medical imaging.
Deployed models also carry out-of-distribution (OOD) monitors
for unfamiliar inputs. We show that DANN can invert this monitor. We align ISIC~2019 (lesion-disjoint
split) to smartphone images (PAD-UFES-20) with a dual-encoder skin lesion classifier. With
gradient reversal, Mahalanobis AUROC on held-out smartphone images falls from $0.825$ to
$0.381$ ($95\%$ CI $[0.358, 0.404]$). The monitor now ranks these images as more
in-distribution than the model's test images. Three clinical datasets unseen in training also
fall below $0.5$ (Fitzpatrick17k $0.405$, MED-NODE $0.288$, SD-198 $0.376$). In-distribution
balanced accuracy barely changes (paired change $-0.009$, $95\%$ CI $[-0.026, +0.006]$), so
the usual checks miss it. Confident ($>0.9$) melanoma-to-nevus errors on unseen datasets
rise from $13\%$ to $51$--$81\%$, and the monitor accepts nearly all of them. In our runs the
inversion on unseen datasets appeared only when the aligned domains differed in class mix and held-out domain leakage
was near chance. Giving the adversary the target's class mix raises AUROC on these three
datasets by $0.24$--$0.37$; removing only the two classes absent from the target changes it by
at most $0.022$. These conditions are not sufficient: CORAL reaches the same leakage without
inverting, whereas kernel MMD alignment also inverts it on smartphone images. DANN moves unfamiliar images toward the
majority class. A standard domain probe then reads chance-level leakage, yet the domain stays
readable within class. Evidence comes from one source--target pair and dual-encoder models with two backbones
(EfficientNet-B3, DINOv2-S/14). We recommend re-checking OOD detection after domain
alignment and measuring leakage within class.
\end{abstract}

\begin{keywords}
domain-adversarial training; out-of-distribution detection; label shift; calibration;
skin lesion classification; deployment monitoring
\end{keywords}

\section{Introduction}

Domain-adversarial training under label shift can make an out-of-distribution (OOD) monitor
rank images from a shifted domain as more in-distribution than the model's own test images.
In our skin lesion experiments, gradient reversal lowers Mahalanobis AUROC on held-out
smartphone images from $0.825$ to $0.381$. On unseen clinical datasets, confident
melanoma-to-nevus errors (confidence above $0.9$) become four to six times more frequent, and
the monitor accepts almost all of these images, as it did before adaptation. The method is meant to make models more robust to shift, and in the same
models the leakage probe it is supposed to
reduce falls to chance. In our runs the inversion on unseen datasets appeared only
when the aligned domains differed in class mix and held-out domain leakage was near chance. Both
conditions held in every run inverted on these datasets, but they are not sufficient: CORAL reaches the same leakage without
inverting, while kernel maximum mean discrepancy (MMD) alignment also inverts detection on the
smartphone images.

Skin lesion classifiers often learn acquisition artefacts such as ink markings, rulers,
dermatoscope type and contributing site, because these correlate with diagnosis in public
datasets~\cite{winkler2019,bissoto2020,daneshjou2022}. A common remedy is to make the
representation invariant to the acquisition domain, usually with domain-adversarial
training and a gradient reversal layer~\cite{ganin2016,bousmalis2016}. Gradient reversal is
in active use in medical imaging. At MIDL 2026, AdvDINO added it to DINOv2 to reduce
slide-specific bias in multiplex immunofluorescence images~\cite{su2026advdino}, and
\citet{zhang2026hospital} used it to remove hospital information from frozen pathology
foundation-model features. Deployed models are also expected to have an OOD monitor, which
flags inputs that differ from the training data so that a clinician can review them. We study
how invariance training affects this monitor. Standard evaluation does not show the problem
(Section~\ref{sec:lesionsplit}).

We trace the inversion to label shift between the aligned domains. ISIC~2019 is $50.8\%$
nevus, while the smartphone images used as the second domain are $12.3\%$ nevus. When two
domains have different class priors, matching their marginal feature distributions forces the
model to misplace the classes of one domain~\cite{zhao2019invariant,tachet2020domain}. We test
what this does to OOD monitoring by changing the class mix that the adversary sees, and we
look at where the OOD images end up in feature space.

\paragraph{Contributions.} We report an empirical problem and a diagnostic check, and
propose no new method.
\begin{enumerate}
\item \emph{The inversion.} Under a lesion-disjoint split, gradient reversal inverts
Mahalanobis OOD detection on held-out smartphone images and on three clinical datasets that
were not used in training (SD-198: $0.708$ to $0.376$). This holds for two training recipes
and for a DINOv2-S/14 backbone, with each model compared with its own $\lam=0$ model (no adversary) at
matched in-distribution accuracy.
\item \emph{Label shift as the driver in our setting.} Setting the class mix seen by the adversary to that of
the target domain removes the inversion of pooled AUROC on the three unseen datasets (AUROC difference
$0.24$--$0.37$). Removing only the two classes absent from the target domain does not remove
it, and in a regression the effect remains at fixed domain leakage.
\item \emph{A diagnostic check.} DANN moves images that differ from the source along the
domain direction toward the majority class. An unweighted domain probe then reads chance,
while a within-class probe still reads the domain (balanced accuracy $0.618$, chance $0.5$). We recommend measuring leakage
within class and checking OOD detection again after alignment.
\end{enumerate}
All inverted models use a dual encoder and are $0.04$--$0.10$ below the balanced accuracy of
empirical risk minimisation (ERM) with the same backbone. None of $15$ single-encoder
gradient-reversal configurations on two backbones reached the invariance target of Section~\ref{sec:arch}, so the inversion
was not tested there. The evidence for label shift is experimental; a Gaussian toy model did not
reproduce the inversion (Appendix~\ref{app:negative}). A milder inversion remains on held-out
smartphone images without label shift, and with a reweighted adversary loss AUROC averaged over ID classes
stays below $0.5$ (Appendix~\ref{app:reweight}).

\begin{figure}[t]
\centering
\includegraphics[width=\textwidth]{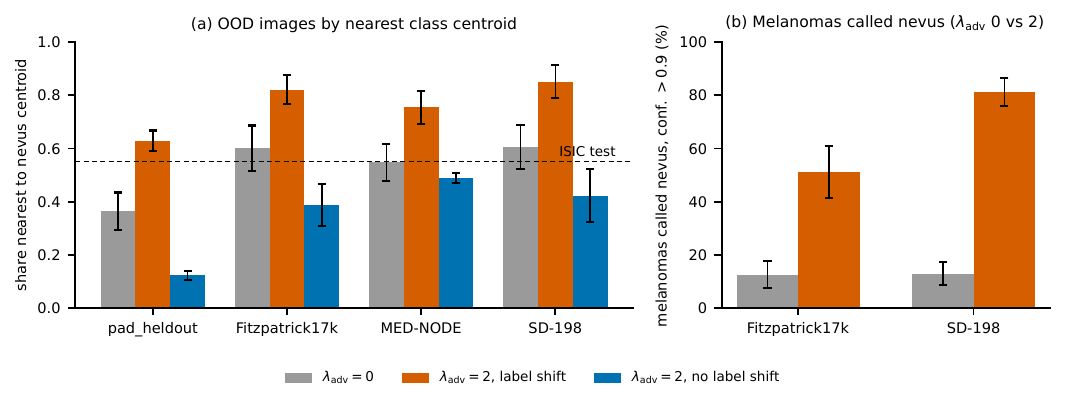}
\caption{What DANN does to unfamiliar images (main recipe, last checkpoint, measured data).
(a) Share of OOD images whose nearest ISIC-train class centroid (class-conditional
Mahalanobis on the aligned lesion latent) is nevus, mean $\pm$ s.d.\ over seeds of the
label-shift runs (Table~\ref{tab:shift}; five seeds, four for $\lam=2$ at shift $0\%$
after excluding the degraded run). Dashed line: the same share for ISIC test images
($0.55$). (b) Share of melanomas from unseen datasets predicted nevus with confidence above
$0.9$, with bootstrap $95\%$ intervals, from the sweep runs (Table~\ref{tab:clinical}; $51.1\%$ and $81.4\%$ at $\lam=2$). With label shift, DANN
moves OOD images into the nevus region; without it, they move away.}
\label{fig:mech}
\end{figure}

\section{Related work}

\paragraph{Shortcuts and invariance in dermatology.}
Ink markings shift melanoma predictions~\cite{winkler2019}, classifiers keep competitive
ISIC accuracy with the lesion masked out~\cite{bissoto2020}, and performance degrades on
darker skin~\cite{daneshjou2022}. Domain-adversarial training~\cite{ganin2016} and domain
separation networks~\cite{bousmalis2016} are the usual remedies, and gradient reversal is still being
extended in medical imaging~\cite{su2026advdino,zhang2026hospital}. Our dual-encoder model is
a domain separation network. We use it to run the intervention and do not claim it as a contribution.

\paragraph{Invariance under label shift.}
When class priors differ between domains, matching marginal feature distributions cannot
also keep the joint error small~\cite{zhao2019invariant}; importance-weighted alignment
(IWDAN, IWCDAN) corrects for this with estimated target class priors~\cite{tachet2020domain},
which can be estimated without target labels by black-box shift estimation~\cite{lipton2018bbse}
or EM~\cite{saerens2002}. These results concern classification error. We study what the same
misalignment does to OOD monitoring, and show that a standard domain-leakage probe
misreports invariance under label shift.

\paragraph{OOD detection after adaptation.}
Full-spectrum OOD detection~\cite{yang2023,zhang2023} asks that covariate-shifted
in-distribution inputs be accepted; our smartphone and clinical images fall in that cell,
and Section~\ref{sec:tolerance} argues that acceptance is safe only when the model also
classifies them. Calibration degrades under shift~\cite{ovadia2019} and after domain
adaptation~\cite{wang2020}. Closest to our observation, Wu et al.\ report Mahalanobis and
ODIN AUROC below $0.5$ after adaptation, with rotated MNIST as in-distribution and rotated
notMNIST as OOD, with DAN, a method based on maximum mean
discrepancy (MMD)~\cite{wu2023meta}, as a baseline in a study of continually adaptive detection. We
show the inversion on medical images and on unseen clinical datasets, trace it to label shift
in our setting, and show that a within-class probe reveals the misalignment that the usual
leakage probe misses.

\section{Materials and methods}

\subsection{Data and splits}\label{sec:data}

\textbf{ISIC~2019}~\cite{tschandl2018,codella2018,combalia2019} (25{,}331 dermoscopic images, eight classes: MEL, NV,
BCC, AK, BKL, DF, VASC, SCC) is the in-distribution source. We split it $64/16/20$ into
train, validation and test \emph{grouped by} \texttt{\detokenize{lesion_id}} ($20\%$ held out for test, then $20\%$ of the remainder for validation; 16{,}211 / 4{,}053 /
5{,}067 images), because in the standard image-level split $60.8\%$ of ISIC~2019 test images share a lesion with
training~\cite{leakagepaper}. \textbf{PAD-UFES-20}~\cite{pacheco2020} (2{,}298 smartphone
photographs, six of the eight classes) is the domain the adversary aligns against. No
per-image PAD label is used as a target in any loss. PAD class proportions enter training in
two places only: to resample or reweight the ISIC images seen by the adversary (Section~\ref{sec:interventions},
Appendix~\ref{app:reweight}) and as importance weights in the IWDAN variants with true or $50$-label priors. PAD labels are
also used at evaluation, for the class-aware probes and the clinical analysis. We split it by patient into \texttt{\detokenize{pad_adv}} (1{,}582
images, 961 patients), seen by the adversarial and context branches, and
\texttt{\detokenize{pad_heldout}} (716 images, 412 patients), never seen; Appendix~\ref{app:padadv} varies the size of \texttt{\detokenize{pad_adv}}.

\textbf{Unseen domains.} Four clinical-photograph datasets enter no part of training:
Fitzpatrick17k~\cite{groh2021} (3{,}887 images obtained), MED-NODE~\cite{giotis2015mednode}
(170 images: 70 melanoma, 100 nevi), SD-198~\cite{sun2016sd198} (6{,}584 images, 198 conditions)
and SCIN~\cite{ward2024scin} (10{,}406 images, 5{,}033 cases; SCIN Data Use License). All four
are used for evaluation only and are not redistributed. SD-198 was obtained from the release
linked by its first author; it states no licence, and its images originate from
DermQuest~\cite{sun2016sd198}.
SCIN is mostly inflammatory conditions; only $0.6\%$ of its images map to the ISIC classes,
so we use it only as an OOD set for detection and report it separately; no label-based
analysis is done on SCIN. We use the labels released with each dataset and relabel nothing. In HAM10000,
one of the sources of ISIC~2019, more than half of the lesions are confirmed by histopathology and the rest by
follow-up, expert consensus or confocal microscopy~\cite{tschandl2018}; in PAD-UFES-20 all skin cancers are
biopsy-proven ($58.4\%$ of its images are biopsied)~\cite{pacheco2020}; Fitzpatrick17k takes its labels from the two
dermatology atlases its images come from~\cite{groh2021}. Images are cropped to a lesion-centred box and resized to
$224\times224$. Code, seeds, split files and preprocessing scripts will be released upon acceptance.
Fitzpatrick17k, SD-198 and SCIN must be obtained from their providers.

\subsection{Model and training}

A dual-encoder model with EfficientNet-B3 backbones produces a lesion latent
$z_\ell\in\mathbb{R}^{16}$ (batch-normalised, $z_\ell^{\mathrm{norm}}$) used for diagnosis
through a linear head, and a context latent $z_c\in\mathbb{R}^{64}$. The objective is
\begin{equation}
\mathcal{L}=\mathcal{L}_{\mathrm{cls}}+\lambda_{\mathrm{ctx}}\mathcal{L}_{\mathrm{ctx}}
+\lam\,\mathcal{L}_{\mathrm{adv}}+\lambda_{\mathrm{orth}}\mathcal{L}_{\mathrm{orth}},
\end{equation}
with $\mathcal{L}_{\mathrm{cls}}$ on ISIC only, $\mathcal{L}_{\mathrm{ctx}}$ a domain
cross-entropy on $z_c$, $\mathcal{L}_{\mathrm{adv}}$ a domain cross-entropy on
$z_\ell^{\mathrm{norm}}$ behind a gradient reversal layer, and $\mathcal{L}_{\mathrm{orth}}$
a squared-cosine penalty between the latents. AdamW (learning rate $10^{-4}$; adversary
$\times30$, classifier $\times0.2$), 40 epochs, domain-balanced batches. We sweep
$\lam\in\{0,0.25,0.5,1,2,4,8\}$ with everything else fixed (seeds $\{42,52,62,72,82\}$ at $\lam\in\{0,2\}$,
$\{42,\ldots,46\}$ elsewhere). A second recipe (A4: $z_\ell\in\mathbb{R}^{64}$, classifier
$\times1$, class-weighted loss) is a robustness check.

\paragraph{Checkpoints.} We report the last checkpoint. Validation balanced accuracy (eight
classes, chance $0.125$) has a lesion-clustered bootstrap SE of $0.023$--$0.026$, and the
best-validation and last checkpoints differ by less than one SE, so best-validation selection
picks early epochs by noise. Best-validation values are given for comparison.

\paragraph{Competence.} Our evidence rests on comparisons of $\lam=2$ with $\lam=0$ paired by seed, where
in-distribution accuracy is matched (Section~\ref{sec:arch}); monitors on ERM or frozen ImageNet features, which
the adversary never sees, do not invert (Appendix~\ref{app:r11}). In absolute terms, in-distribution balanced
accuracy at $\lam=0$ is $0.481$ (main recipe, last checkpoint) and $0.520$ (A4), against $0.558\pm0.022$ for a
standard single-encoder ERM on the same split (five seeds). We call a model competent if it is within $0.03$ of
ERM with the same backbone ($\ge0.528$ here). No dual-encoder model meets this margin, the main one included,
and we report this as a limitation. Most of the gap to published ISIC numbers comes from the
lesion-disjoint split: separating lesions lowers balanced accuracy by about $0.20$, and on the
image-level split, where test images share lesions with training, the same model reaches
$0.69$ (Table~\ref{tab:imagelevel}, leaky split; Appendix~\ref{app:imagelevel})~\cite{leakagepaper}.

\subsection{Interventions on label shift}
\label{sec:interventions}

\textbf{Class mix seen by the adversary.} Keeping the classification loss on all of ISIC,
we resample only the ISIC images fed to the adversarial branch so that their class mix is
ISIC's own (shift $100\%$, the default), halfway to PAD's (shift $50\%$), or PAD's (shift $0\%$, no label
shift between the aligned domains), at $\lam\in\{0.5,2\}$ with five seeds.
Because PAD has no DF or VASC, shift $0\%$ also removes these two classes from the adversary's
ISIC stream, so it changes the class set as well as the priors. A six-class control separates the two:
it removes only DF and VASC ($1.9\%$ of ISIC train) from the adversary's ISIC stream and keeps ISIC's
priors over the other six classes (total variation $0.019$ from ISIC's mix and $0.579$ from PAD's), at
$\lam\in\{0.5,2\}$ with five seeds. Shift $50\%$ keeps all eight classes.

\textbf{Importance-weighted alignment.} IWDAN and IWCDAN~\cite{tachet2020domain} reweight
the source in the adversarial loss by target class priors. In the original method the
weights are estimated online during training from unlabelled target predictions; as
alternatives we use priors from $50$ labelled \texttt{\detokenize{pad_adv}} images (a few-label setting) and
the true \texttt{\detokenize{pad_adv}} priors (an oracle, which cannot be deployed). Black-box shift
estimates~\cite{lipton2018bbse} on the final checkpoints are used only as a diagnostic, and an EM
estimator~\cite{saerens2002} failed as implemented and is not used. Conditional domain-adversarial
networks (CDAN)~\cite{long2018cdan} are the class-conditional baseline.

\subsection{Measurements}\label{sec:measure}

\paragraph{OOD detection.} Class-conditional Mahalanobis with shared
covariance~\cite{lee2018} (primary), $k$-NN~\cite{sun2022}, maximum cosine to a class
centroid, maximum softmax probability (MSP)~\cite{hendrycks2017} and energy~\cite{liu2020}, all
fit on ISIC train. Here OOD images are photographs from acquisition sources that the
classifier was not trained on. PAD-UFES-20 and MED-NODE contain only ISIC classes, while most
Fitzpatrick17k, SD-198 and SCIN images show conditions outside them
(Appendix~\ref{app:r11}), so the OOD sets mix domain shift with new classes. The monitor flags
an image for review when its score falls beyond a threshold that accepts $95\%$ of ISIC
validation images (Section~\ref{sec:confidently}). The area under the ROC curve (AUROC) treats OOD as the positive class, so $0.5$ is chance and values
below $0.5$ mean OOD images score as more familiar than in-distribution (ID) test images. Whether accepting an image is safe also depends on the
accuracy on it (Section~\ref{sec:tolerance}). The five scores
are functions of the same latent, so they are not independent evidence.

\paragraph{Inversion.} A cell (one recipe, $\lam$ and evaluation set) is inverted when the $95\%$ cluster-bootstrap interval of the
seed-mean Mahalanobis AUROC, and the intervals of at least three seeds, lie below $0.5$
(resampling details in Appendix~\ref{app:measure}). Runs with in-distribution balanced
accuracy below $0.25$ are excluded as degraded and reported.

\paragraph{Domain leakage.} Leakage is the balanced accuracy (chance $0.5$) of a probe for the
source dataset on frozen $z_\ell^{\mathrm{norm}}$, read in three ways: (i) the \emph{all-PAD probe}, the linear probe of
earlier work, scored against all of PAD, including images the adversary trained on;
(ii) unweighted \emph{held-out probes} (linear, the default, MLP, $k$-NN), as usually reported;
(iii) class-balanced probes, with both domains reweighted to a common class mix, and
within-class probes, the class-size-weighted mean of per-class probes
(Appendix~\ref{app:measure}).

\paragraph{Calibration and diagnosis.} Expected calibration error (ECE, 15 bins) on ISIC test and
on \texttt{\detokenize{pad_heldout}} (six shared classes), and the ISIC classifier's balanced accuracy there.


\section{Results}

\subsection{OOD detection inverts while in-distribution metrics stay flat}
\label{sec:lesionsplit}
\label{sec:arch}

\begin{table}[t]
\centering
\caption{The adversarial-weight sweep (main recipe, lesion-disjoint ISIC split, last
checkpoint). Mean $\pm$ s.d.\ over five seeds per $\lam$ ($\{42,52,62,72,82\}$ at $\lam\in\{0,2\}$,
$\{42,\ldots,46\}$ otherwise). Leakage: linear domain probe on held-out images (chance $0.5$). ID: balanced
accuracy, eight classes (chance $0.125$). Mahalanobis AUROC, OOD positive; $k$: seeds whose
interval lies below $0.5$. Bold: inversion criterion met. MED-NODE, SD-198 and SCIN for the same runs: Table~\ref{tab:dialrest}; best-validation values: Appendix~\ref{app:bestval}.}
\label{tab:dial}
\begin{tabular}{rcccccc}
\toprule
$\lam$ & leakage & ID bal.\ acc & \texttt{\detokenize{pad_heldout}} & $k$ & Fitzpatrick17k & $k$ \\
\midrule
0 & $0.842\pm0.050$ & $0.481\pm0.016$ & $0.825\pm0.022$ & 0/5 & $0.712\pm0.013$ & 0/5 \\
0.25 & $0.502\pm0.002$ & $0.481\pm0.010$ & $\mathbf{0.445\pm0.022}$ & 4/5 & $\mathbf{0.396\pm0.032}$ & 5/5 \\
0.5 & $0.508\pm0.010$ & $0.484\pm0.005$ & $\mathbf{0.415\pm0.016}$ & 5/5 & $\mathbf{0.377\pm0.046}$ & 5/5 \\
1 & $0.505\pm0.005$ & $0.482\pm0.017$ & $\mathbf{0.390\pm0.022}$ & 5/5 & $\mathbf{0.388\pm0.039}$ & 5/5 \\
2 & $0.507\pm0.009$ & $0.472\pm0.018$ & $\mathbf{0.381\pm0.023}$ & 5/5 & $\mathbf{0.405\pm0.031}$ & 5/5 \\
4 & $0.527\pm0.035$ & $0.480\pm0.016$ & $\mathbf{0.416\pm0.034}$ & 5/5 & $\mathbf{0.354\pm0.066}$ & 5/5 \\
8 & $0.520\pm0.028$ & $0.480\pm0.018$ & $\mathbf{0.439\pm0.020}$ & 5/5 & $\mathbf{0.383\pm0.036}$ & 5/5 \\
\bottomrule
\end{tabular}
\end{table}

\begin{figure}[t]
\centering
\includegraphics[width=\textwidth]{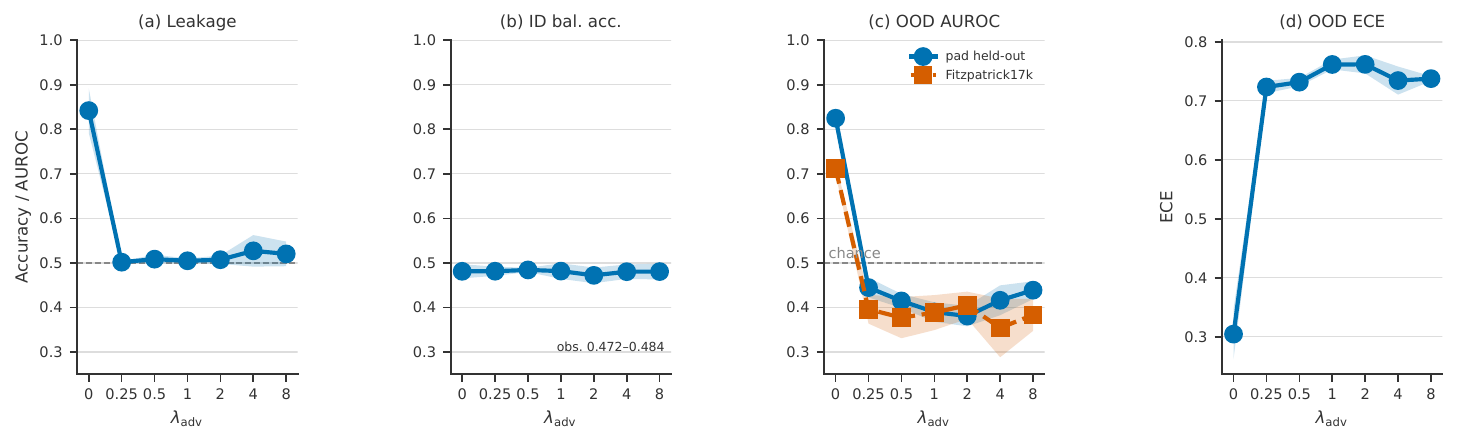}
\caption{The adversarial-weight sweep at the last checkpoint (main recipe, five seeds;
mean $\pm$ s.d.). Held-out domain leakage falls to chance and in-distribution balanced accuracy
stays flat, while Mahalanobis AUROC on \texttt{\detokenize{pad_heldout}} and Fitzpatrick17k falls below
$0.5$ and calibration error on \texttt{\detokenize{pad_heldout}} (OOD ECE) rises. Monitoring accuracy and leakage alone would show
no problem.}
\label{fig:dial}
\end{figure}

\paragraph{The sweep.} At the last checkpoint, Mahalanobis AUROC on \texttt{\detokenize{pad_heldout}}
falls from $0.825$ at $\lam=0$ to $0.445$ at $\lam=0.25$ and stays between $0.381$ and $0.445$
at every larger weight, meeting the inversion criterion at all six non-zero weights; on
Fitzpatrick17k it falls from $0.712$ to $0.354$--$0.405$ (Table~\ref{tab:dial}, Figure~\ref{fig:dial}). At
$\lam=2$ the seed-mean interval is $[0.358, 0.404]$ on \texttt{\detokenize{pad_heldout}} and
$[0.392, 0.419]$ on Fitzpatrick17k. In-distribution balanced accuracy stays within
$0.472$--$0.484$ (paired $\lam=2$ minus $\lam=0$: $-0.009$, $95\%$ CI $[-0.026, +0.006]$) and
in-distribution ECE within $0.202$--$0.210$, while ECE on \texttt{\detokenize{pad_heldout}}
rises from $0.305$ to $0.724$--$0.762$.
All five scores fall below $0.5$ on \texttt{\detokenize{pad_heldout}} at $\lam=2$ (seed means: $k$-NN $0.400$,
cosine $0.396$, MSP $0.411$, energy $0.425$); at the best-validation checkpoint the standard
$k$-th-neighbour $k$-NN gives the same values as our mean-of-$k$ variant within $0.01$. Checkpoint selection is discussed in Section~\ref{sec:discussion-ckpt}.

\paragraph{Unseen domains.} The inversion is not confined to the domain the adversary was
trained against (Table~\ref{tab:unseen}). On three clinical datasets that entered no part of
training, Mahalanobis AUROC falls from $0.712$ to $0.405$ (Fitzpatrick17k), $0.559$ to $0.288$
(MED-NODE) and $0.708$ to $0.376$ (SD-198) at $\lam=2$, inverted in all five seeds and at every
$\lam\ge0.25$ on MED-NODE and SD-198 (Table~\ref{tab:dialrest}). Clustering near-duplicate SD-198 images ($6{,}016$ clusters)
leaves every interval and verdict unchanged. On SCIN, detection falls from $0.723$ to $0.551$
without inverting. Label space does not explain this either. When Fitzpatrick17k and SD-198 are split
by whether a condition maps to an ISIC class, both parts invert at $\lam=2$ (Appendix~\ref{app:r11}).

\paragraph{Second backbone.} With DINOv2-S/14 in place of EfficientNet-B3 (dual encoder, five
seeds), Mahalanobis AUROC on \texttt{\detokenize{pad_heldout}} falls from $0.831\pm0.029$ at $\lam=0$ to
$0.448\pm0.045$ at $\lam=2$, with all-PAD leakage $0.576\pm0.034$ (EfficientNet-B3 at $\lam=2$: $0.634$, Table~\ref{tab:shift}); Fitzpatrick17k falls from $0.778\pm0.016$
to $0.472\pm0.067$, and the inversion criterion is met on \texttt{\detokenize{pad_heldout}} and on all three
labelled unseen datasets (Appendix~\ref{app:dino}). This run does not rule out low competence as an
explanation: at $\lam=0$ the dual model reaches $0.470\pm0.015$ balanced accuracy against $0.565\pm0.015$
for ERM with the same backbone, a gap of $0.095$, above our $0.03$ margin, and selecting the backbone
learning rate on validation did not close it. However, the dual model at $\lam=0$ is equally weak
and still detects well. Paired by seed, $\lam=2$ minus $\lam=0$ changes balanced accuracy by
$-0.009$ $[-0.026, +0.006]$ (EfficientNet-B3) and $-0.008$ $[-0.014, -0.002]$ (DINOv2-S, a fall of less
than $0.01$), but \texttt{\detokenize{pad_heldout}} AUROC by $-0.444$ and $-0.383$ (Appendix~\ref{app:limits}).
At matched accuracy the adversary inverts detection, so low accuracy alone does not cause it. ERM with DINOv2 is
already below $0.5$ on MED-NODE ($0.452\pm0.033$), so MED-NODE is the weakest of the three.

\paragraph{Other splits and recipes.} On three further lesion-disjoint splits of ISIC,
Mahalanobis AUROC on \texttt{\detokenize{pad_heldout}} falls from $0.82$--$0.83$ at $\lam=0$ to
$0.39$--$0.43$ at $\lam=2$, and the three labelled unseen datasets fall below $0.5$ as well
(Appendix~\ref{app:splits}). A second recipe (A4) also inverts at $\lam=0.5$ and $\lam=2$
(Table~\ref{tab:unseen}). Our \emph{invariance target} is held-out leakage of $0.552$: the dual-encoder value at $\lam=2$ ($0.502$, best-validation checkpoint; $0.507$ at the last) plus $0.05$. A single-encoder EfficientNet-B3 DANN did not reach it on the
lesion-disjoint split. In its best configuration ($\lam=4$, three seeds, last checkpoint) held-out leakage stayed at
$0.699$, and Mahalanobis AUROC on \texttt{\detokenize{pad_heldout}} was $0.524$
$[0.498, 0.550]$, with no seed below $0.5$ ($0.686$ $[0.665, 0.706]$ for the $\lam=0$ control).
The inversion is therefore untested for this model (Appendix~\ref{app:limits}).
We then screened
$27$ single-encoder configurations on EfficientNet-B3 and DINOv2-S/14 (seed $42$; held-out leakage computed without OOD scores): $15$ with gradient
reversal (warm-up, fixed $\lam$, extra adversary steps) and $12$ with multi-kernel MMD (MK-MMD)~\cite{long2015} or CORAL~\cite{sun2016coral} penalties
(Appendix~\ref{app:r8}). A run passed this \emph{screening gate} if held-out leakage was at most $0.60$, in-distribution
balanced accuracy stayed within $0.05$ of ERM (a looser gate than our $0.03$ margin, used only for this
single-seed screen) and the run was not degraded (balanced accuracy below $0.25$). No gradient-reversal configuration passed
(leakage $0.685$--$0.727$ for EfficientNet-B3 and $0.772$--$0.930$ for DINOv2-S/14). The one
passing run, MK-MMD at weight $30$ on DINOv2-S/14 (leakage $0.600$), did not hold over five
seeds ($0.604\pm0.018$), so the detection test did not take place for single-encoder models.
As a descriptive observation only, the five-seed MK-MMD models had in-distribution balanced accuracy
$0.547$ against $0.565$ for ERM, and lower Mahalanobis AUROC on \texttt{\detokenize{pad_heldout}}
($0.540$ against $0.591$) and Fitzpatrick17k ($0.519$ against $0.704$), in the same direction
as the matched-accuracy comparison above.

\begin{table}[t]
\centering
\caption{Unseen domains: Mahalanobis AUROC at $\lam=0$ and $\lam=2$ (seed mean, $95\%$ interval at
$\lam=2$) and the number of seeds whose interval lies below $0.5$. Last checkpoint. Intervals:
patient (\texttt{\detokenize{pad_heldout}}), near-duplicate cluster (Fitzpatrick17k, SD-198), case (SCIN),
image (MED-NODE). Outside this table SD-198 is resampled by image; every verdict is the same. DINOv2: dual-encoder DINOv2-S/14.}
\label{tab:unseen}
\begin{tabular}{llcccc}
\toprule
recipe & set & $\lam=0$ & $\lam=2$ & seeds $<0.5$ & inverted \\
\midrule
main & \texttt{\detokenize{pad_heldout}} & $0.825$ & $0.381$ $[0.358, 0.404]$ & 5/5 & yes \\
main & Fitzpatrick17k & $0.712$ & $0.405$ $[0.392, 0.419]$ & 5/5 & yes \\
main & MED-NODE & $0.559$ & $0.288$ $[0.263, 0.315]$ & 5/5 & yes \\
main & SD-198 & $0.708$ & $0.376$ $[0.362, 0.388]$ & 5/5 & yes \\
main & SCIN & $0.723$ & $0.551$ $[0.538, 0.564]$ & 0/5 & no \\
\midrule
A4 & \texttt{\detokenize{pad_heldout}} & $0.786$ & $0.452$ $[0.425, 0.478]$ & 4/5 & yes \\
A4 & Fitzpatrick17k & $0.821$ & $0.458$ $[0.445, 0.471]$ & 3/5 & yes \\
A4 & MED-NODE & $0.560$ & $0.298$ $[0.271, 0.326]$ & 5/5 & yes \\
A4 & SD-198 & $0.799$ & $0.430$ $[0.419, 0.441]$ & 5/5 & yes \\
A4 & SCIN & $0.822$ & $0.659$ $[0.648, 0.670]$ & 0/5 & no \\
\midrule
DINOv2 & \texttt{\detokenize{pad_heldout}} & $0.831$ & $0.448$ $[0.425, 0.471]$ & 4/5 & yes \\
DINOv2 & Fitzpatrick17k & $0.778$ & $0.472$ $[0.459, 0.486]$ & 3/5 & yes \\
DINOv2 & MED-NODE & $0.580$ & $0.363$ $[0.335, 0.389]$ & 5/5 & yes \\
DINOv2 & SD-198 & $0.790$ & $0.461$ $[0.449, 0.474]$ & 4/5 & yes \\
DINOv2 & SCIN & $0.716$ & $0.551$ $[0.538, 0.565]$ & 1/5 & no \\
\bottomrule
\end{tabular}
\end{table}

\subsection{Label shift between the aligned domains drives the inversion in this setting}
\label{sec:site}

\paragraph{Intervention.} The class-mix and reweighting runs are interventions; the
fixed-leakage regression and the correlations of Section~\ref{sec:mechanism} are statistical
evidence, and the class-misalignment account there is our interpretation. Changing the class mix of the ISIC images the adversary sees
(Section~\ref{sec:interventions}) turns the inversion on unseen domains on and off (Table~\ref{tab:shift}): paired by seed,
removing the label shift (shift $0\%$) raises AUROC at $\lam=2$ by $0.361$ (Fitzpatrick17k), $0.243$
(MED-NODE) and $0.372$ (SD-198); per-level results are in Appendix~\ref{app:shift}. The six-class control
stays inverted on all three at $\lam=2$ ($0.362$, $0.312$, $0.339$) and recovers only $6.3\%$, $5.8\%$ and
$3.7\%$ of the AUROC gap between shift $100\%$ and $0\%$ (Appendix~\ref{app:sixclass}), so the change in class
support does not explain the effect. Resampling also changes which ISIC images the adversary sees. When
the adversary keeps the unchanged ISIC stream and only its domain loss is reweighted to PAD's class mix,
no set meets the inversion criterion at either $\lam$; paired by seed, AUROC at $\lam=2$ rises by $0.321$
(Fitzpatrick17k), $0.211$ (MED-NODE), $0.332$ (SD-198) and $0.227$ (\texttt{\detokenize{pad_heldout}})
(Appendix~\ref{app:reweight}). In this protocol the effect follows the class priors the adversary aligns,
but all-PAD leakage rises here as well ($0.757$ vs $0.634$), so priors and depth of invariance are not separated. Averaged over ID classes rather
than pooled, AUROC is already near or below chance at $\lam=0$ and stays below $0.5$ with PAD's priors, roughly the weak level before adaptation.

\paragraph{Matched leakage.} Removing label shift (shift $0\%$) also leaves more domain information in the
latent (all-PAD leakage $0.791$ vs $0.634$), but a regression of unseen-domain AUROC on label-shift
level and leakage keeps a label-shift coefficient of $-0.108$ to $-0.173$ at fixed leakage on
all three unseen datasets (one point per run; the coefficient rests on $6$ cells and $29$ runs,
Appendix~\ref{app:shift}). This supports the label-shift explanation in the settings tried.

\paragraph{A natural example without DANN.} Label shift alone can invert a class-conditional
Mahalanobis score: training on BCN (BCN20000) and treating the more nevus-heavy HAM (HAM10000) as OOD gives AUROC
$0.369$ at $\lam=0$, and reweighting HAM to BCN's class mix brings it to $0.489$ (post hoc;
Appendix~\ref{app:site}). In the main setting the OOD sets are \emph{less} nevus-heavy than
ISIC, so detection works at $\lam=0$, and DANN creates the condition by moving them toward
nevus (Figure~\ref{fig:mech}a).

\paragraph{Other alignment objectives.} The inversion is not specific to gradient reversal.
Replacing the adversary with a multi-kernel MMD penalty~\cite{long2015} on the same model, at
held-out leakage matched to gradient reversal ($0.506$, against $0.502$ for gradient reversal at $\lam=2$ at its best-validation checkpoint and $0.507$ at its last) and with in-distribution
accuracy within $0.04$, inverts detection on \texttt{\detokenize{pad_heldout}} ($0.354\pm0.022$; all five
scores $0.34$--$0.43$), as \citet{wu2023meta} observed with rotated MNIST and notMNIST. On the unseen datasets it falls to near chance without inverting
(Fitzpatrick17k $0.553$, MED-NODE $0.523$, SD-198 $0.535$). CORAL alignment~\cite{sun2016coral} at the same leakage
leaves detection intact ($0.820$; $0.788$, $0.702$, $0.788$). In our runs, matching the full feature distribution (adversarially or with
kernel MMD) misaligned classes under label shift, while matching second moments did not. Other objectives on the image-level split are in Appendix~\ref{app:single}.

\begin{table}[t]
\centering
\caption{Label-shift intervention: Mahalanobis AUROC (main recipe, last checkpoint) by the
class mix the adversary sees. Shift $100\%$: ISIC's own mix; $0\%$: PAD's mix. Leakage: all-PAD probe (linear
probe on ISIC test against all of PAD, as in earlier work). Shift $0\%$ at $\lam=2$: four seeds after excluding one degraded run (in-distribution
balanced accuracy $0.139<0.25$). These runs are trained separately from the sweep with the same recipe and seeds, so shift
$100\%$ differs from Table~\ref{tab:dial} by run-to-run variation (e.g.\ $0.368$ vs $0.381$ on
\texttt{\detokenize{pad_heldout}} at $\lam=2$).}
\label{tab:shift}
\begin{tabular}{rccccccc}
\toprule
$\lam$ & shift & leakage & \texttt{\detokenize{pad_heldout}} & Fitzpatrick17k & MED-NODE & SD-198 & SCIN \\
\midrule
0 & -- & $0.928$ & $0.825$ & $0.712$ & $0.559$ & $0.708$ & $0.723$ \\
0.5 & $0\%$ & $0.783$ & $0.498$ & $0.672$ & $0.525$ & $0.664$ & $0.718$ \\
0.5 & $50\%$ & $0.637$ & $0.486$ & $0.455$ & $0.312$ & $0.428$ & $0.567$ \\
0.5 & $100\%$ & $0.628$ & $0.361$ & $0.385$ & $0.310$ & $0.365$ & $0.534$ \\
2 & $0\%$ & $0.791$ & $0.458$ & $0.691$ & $0.541$ & $0.694$ & $0.732$ \\
2 & $50\%$ & $0.647$ & $0.469$ & $0.457$ & $0.322$ & $0.432$ & $0.583$ \\
2 & $100\%$ & $0.634$ & $0.368$ & $0.340$ & $0.298$ & $0.325$ & $0.519$ \\
\bottomrule
\end{tabular}
\end{table}

\subsection{Mechanism: misaligned classes behind chance-level leakage}
\label{sec:mechanism}
\label{sec:nonmediation}

\paragraph{Unfamiliar images move to the majority class.} At $\lam=2$ with full label shift (Figure~\ref{fig:mech}a),
the share of \texttt{\detokenize{pad_heldout}} images whose nearest class centroid is nevus rises from
$0.36$ to $0.63$, and to $0.75$--$0.85$ on the unseen sets; without label shift it falls to
$0.12$ on \texttt{\detokenize{pad_heldout}} and is $0.39$--$0.49$ on the unseen sets. Images of non-nevus classes are pulled into the nevus region:
split by true class, non-nevus OOD images fall to AUROC $0.42$ (main recipe) and $0.47$ (A4),
whereas images still nearest a non-nevus centroid stay at $0.62$ and $0.64$. Let $\mathrm{AUROC}_c$ compare all OOD images with the ID test images of
class $c$. Because AUROC averages over ID samples, the pooled AUROC equals
$\sum_c \pi_c\,\mathrm{AUROC}_c$, with $\pi_c$ the share of class $c$ in the ID test set (verified
numerically to $10^{-15}$). Nevus is half of the ISIC test set, so OOD images in the nevus
region can push the pooled score below chance.

\paragraph{The displacement follows the domain direction.} For each OOD image we measured
how far it lies along the direction separating ISIC from PAD in the $\lam=0$ model, and how
much closer to its nearest ID centroid it moves at $\lam=2$. The two correlate on every
lesion dataset (Spearman $0.33$--$0.47$), while the deviation orthogonal to that direction
does not predict the pull ($|\rho|\le0.07$ on four of five sets). Between two $\lam=0$ models
of different seeds the same correlation is smaller ($0.11$--$0.29$); the DANN-specific
excess exceeds $0.15$ on all four unseen datasets ($0.18$--$0.33$) but not on
\texttt{\detokenize{pad_heldout}} ($0.057$), and is larger in the backbone features before the lesion projection ($0.24$--$0.45$
on all five; Appendix~\ref{app:domain}).

\paragraph{Chance-level leakage hides the misalignment.} The all-PAD probe of
Table~\ref{tab:shift} is scored partly on images the adversary trained on,
which is why it reads $0.928$ at $\lam=0$ against $0.842$ for the held-out probe of Table~\ref{tab:dial}. On held-out images
a linear probe reads the domain at about chance from $\lam=0.25$ on ($0.502$--$0.527$ at the
last checkpoint, Table~\ref{tab:dial}), but a $k$-NN probe still reads it ($0.55$--$0.61$ from
$\lam=0.5$ on; best-validation checkpoint, Appendix~\ref{app:probes}), and under label shift an unweighted probe misreports
invariance (Table~\ref{tab:probes}). With full label shift DANN reaches $0.510$ on an
unweighted held-out probe, yet within each class the domain remains decodable ($0.618$),
more so than in any other condition. Correcting the class mix the adversary aligns (shift
$0\%$, or importance weighting with the true priors) raises the unweighted reading
($0.63$--$0.65$) while lowering the within-class one ($0.55$--$0.58$). We read this as DANN
matching the marginal distributions by misaligning classes, as predicted by the theory of
\citet{zhao2019invariant}. These probe analyses were post hoc, and they suggest measuring
leakage within class.

\begin{table}[t]
\centering
\caption{Domain leakage on held-out images under three probes, and unseen-domain detection
($\lam=2$, main recipe, last checkpoint); probes as defined in Section~\ref{sec:measure}. Fitz: Mahalanobis AUROC on Fitzpatrick17k. DANN rows come from the runs of Table~\ref{tab:shift} and are separate from the sweep of Table~\ref{tab:dial}.}
\label{tab:probes}
\begin{tabular}{lcccc}
\toprule
condition & unweighted & class-balanced & within-class & Fitz \\
\midrule
DANN, shift $100\%$ & $0.510$ & $0.602$ & $0.618$ & $0.340$ \\
DANN, shift $0\%$ & $0.630$ & $0.522$ & $0.555$ & $0.691$ \\
IWDAN (online) & $0.534$ & $0.562$ & $0.597$ & $0.508$ \\
IWDAN (50 labels) & $0.652$ & $0.545$ & $0.583$ & $0.741$ \\
IWDAN (true priors) & $0.645$ & $0.549$ & $0.576$ & $0.717$ \\
\bottomrule
\end{tabular}
\end{table}

\subsection{Safety-relevant misclassification and mitigation}
\label{sec:confidently}
\label{sec:adversarial}

\paragraph{Melanomas called benign.} With a threshold accepting $95\%$ of ISIC validation
images, $0.90$--$1.00$ of the malignant images from unseen datasets are accepted at both
$\lam=0$ and $\lam=2$, so the monitor does not catch them in either case. The classifier
changes instead: the share of melanomas predicted nevus with confidence above $0.9$ rises from
$12.5\%$ $[7.5, 17.6]$ to $51.1\%$ $[41.4, 61.0]$ on Fitzpatrick17k ($n=83$) and from $12.9\%$
$[8.8, 17.2]$ to $81.4\%$ $[75.9, 86.5]$ on SD-198 ($n=113$) between $\lam=0$ and $\lam=2$
(Appendix~\ref{app:clinical}); BCC, SCC and AK follow the same pattern ($50$--$87\%$ at
$\lam=2$). Removing the label shift seen by the adversary (shift $0\%$) lowers the melanoma
share at $\lam=2$ from $53.0\%$ to $21.4\%$ on Fitzpatrick17k and from $83.2\%$ to $33.8\%$
on SD-198 (retrained runs of Table~\ref{tab:shift}).
As an evaluation read-out only (the FPR@95TPR protocol, with the threshold at the $95$th
percentile of ISIC test scores), the Mahalanobis monitor accepts $91.1\%$ of
\texttt{\detokenize{pad_heldout}} images as ID at $\lam=0$ and $96.1\%$ at $\lam=2$
(Appendix~\ref{app:clinical}). The monitoring threshold above uses validation images only.

\paragraph{No reliable scoring-side fix among the variants tested.} Reversing the sign of the
score does not help. At $\lam\ge0.5$ the reversed score reaches only $0.56$--$0.65$ on
\texttt{\detokenize{pad_heldout}} and Fitzpatrick17k (one minus the values in Table~\ref{tab:dial}); at the
best-validation checkpoint its false-positive rate at $95\%$ true-positive rate is $0.84$--$0.98$ across
datasets. At $\lam=0$ it would turn $0.825$ into $0.175$ (Appendix~\ref{app:flip}). Relative Mahalanobis~\cite{ren2021relative} and per-class
standardised distances stay below $0.5$ on all three unseen datasets at $\lam=2$. Reversing the score would also help only if one could tell that the model is inverted, and that
takes a labelled OOD set. Among the variants we tried, only changes during training,
through the class priors used by the adversary, improved detection.

\paragraph{Importance-weighted alignment.} With target class priors estimated online without
labels, as in the original IWDAN, the estimate stays about $0.5$ total variation from the truth
and detection recovers only in part ($32$--$45\%$ at $\lam=2$ and $66$--$76\%$ at $\lam=0.5$ of the drop in five-seed mean AUROC from $\lam=0$ to DANN; MED-NODE stays inverted). With priors from $50$ labelled target images,
detection on the unseen domains returns to the level obtained with the true priors, but
in-distribution balanced accuracy drops from $0.48$ to $0.39$--$0.40$ (post hoc). CDAN and
IWCDAN stay inverted at $\lam=2$; details are in Appendix~\ref{app:prior}.\looseness=-1

\section{Discussion}

\paragraph{Accepting shifted inputs.}\label{sec:tolerance}
Full-spectrum OOD detection argues that covariate-shifted inputs should be
accepted~\cite{yang2023}. After DANN, our models accept images from unseen datasets more
readily than their own test images, but their cross-domain balanced accuracy on \texttt{\detokenize{pad_heldout}}
is only $0.244$ at $\lam=2$ (chance $0.167$). AUROC below $0.5$ means that the ranking is
reversed: the monitor scores the shifted images as more typical than real in-distribution
data. Whether a monitor tolerates shifted inputs is a separate question. It depends on the
acceptance rate at the deployed threshold ($0.90$--$1.00$ here, Appendix~\ref{app:clinical})
and on the accuracy on the same images, and a claim of tolerance should report both.

\paragraph{How label shift affects the monitor.}
Our results show what the class misalignment predicted by \citet{zhao2019invariant} does to a
distance-based monitor. OOD images that differ from the source along the domain
direction are moved into the region of the majority class, and a class-conditional score
then treats them as typical. A monitor on features the adversary never sees does not invert:
on an ERM EfficientNet-B3 or a frozen ImageNet EfficientNet-B3, no labelled OOD set meets the
inversion criterion (\texttt{\detokenize{pad_heldout}} $0.708$ and $0.792$), while the dual latent of the same $\lam=2$ models does ($0.381$; Appendix~\ref{app:r11}).
A DANN trained from BCN against HAM
(prior total variation $0.36$) reached held-out leakage $0.599$ at $\lam=2$, only just under the $0.60$ leakage gate of our screen,
with in-distribution balanced accuracy of $0.366$. It did not invert
detection on Fitzpatrick17k, MED-NODE or SD-198, but it is a weak test, so the inversion under DANN rests on one
source--target pair (ISIC$\to$PAD-UFES-20). Without label
shift the inversion is only seen on the adversary's target domain, where a smaller
within-class pull remains. The same misplacement explains why the unweighted domain probe reaches
chance: it measures marginal alignment and cannot see how each class is aligned. Our
experiments do not establish why a plain single-encoder DANN brings detection to chance
without inverting it. Our hypothesis is that it never reaches the depth of invariance at
which classes are misaligned: even with a stronger adversary its held-out leakage stayed at
$0.699$ on the lesion-disjoint split, and none of the gradient-reversal configurations in the
single-encoder screen went below $0.685$ (Appendix~\ref{app:r8}).

\paragraph{Checkpoint selection.}\label{sec:discussion-ckpt}
We noticed after the sweep that at $\lam=0.25$ the last checkpoint is inverted on both
\texttt{\detokenize{pad_heldout}} and Fitzpatrick17k, while best-validation selection picks earlier
epochs where the seeds still disagree (seed s.d.\ $0.121$). Validation accuracy does not
separate these checkpoints, so a model selected in the usual way may look safe only because
training was stopped early.

\paragraph{Related gaps in vision-language models.}
A similar gap between a headline score and what a model relies on appears in vision-language
models. On BedBench, a controlled 3D reasoning benchmark, models can get individual judgments
right while the exact answer about the same objects stays wrong, and image-removal controls show
that some apparent successes need no visual evidence~\cite{bedbench}. In medical
vision-language models, the chain of thought can be only loosely aligned with the image regions
it refers to~\cite{schain}. Our monitor case has the same form: in-distribution balanced
accuracy barely changes after DANN, while more melanomas from unseen datasets are confidently
predicted as nevus and accepted by the monitor. A natural next check is whether grounded
explanations stay faithful on inputs that an OOD monitor accepts.

\medskip
\noindent\fbox{\begin{minipage}{\dimexpr\textwidth-2\fboxsep-2\fboxrule\relax}
\textbf{Recommendations.} After a domain-alignment step:
\begin{itemize}
\setlength{\itemsep}{0pt}
\item[(i)] check OOD detection again on images from unseen sources, per class and pooled;
\item[(ii)] report domain leakage within class as well as unweighted;
\item[(iii)] compare the class priors of the aligned domains and correct for them if they differ: online IWDAN without labels recovered $66$--$76\%$ of the lost AUROC on \texttt{\detokenize{pad_heldout}} and Fitzpatrick17k at $\lam=0.5$ ($32$--$45\%$ at $\lam=2$) without loss of in-distribution accuracy (MED-NODE stayed inverted), and a small labelled target sample brought detection to the true-prior level (post hoc);
\item[(iv)] report results for more than one checkpoint.
\end{itemize}
\end{minipage}}

\section{Limitations}
\label{sec:limitations}

\begin{itemize}
\setlength{\itemsep}{0pt}
\item Scope: dermatology only, one source--target pair; the spread to unseen domains is shown for gradient reversal. A DANN from BCN to HAM showed no inversion on the unseen datasets, but that model was weak (in-distribution balanced accuracy $0.366$) and only just met the leakage gate ($0.599$), so it is a weak test.
\item Other modalities: could not be tested; DANN did not remove hospital information on Camelyon17 while preserving the classifier, and the chest-radiograph OOD set was near chance before adaptation ($0.522$; Appendix~\ref{app:external}).
\item Architecture: no single-encoder DANN reached invariance with EfficientNet-B3 or DINOv2-S/14 in 15 gradient-reversal configurations (27 screened in total), so the inversion is untested there.
\item Competence: no dual-encoder model is within our $0.03$ margin of ERM (gap $0.04$--$0.08$, $0.095$ for DINOv2), and an 80-epoch schedule did not close it; the evidence rests on comparisons at matched accuracy.
\item Statistics: MED-NODE, and SD-198 outside Table~\ref{tab:unseen}, are resampled by image; the five scores share one latent.
\item Mechanism: a Gaussian toy model with label shift did not reproduce the inversion (Appendix~\ref{app:negative}).
\item Warning signals: none computed on in-distribution data alone flagged inverted runs.
\item Mitigation: the few-label remedy is post hoc and costs in-distribution accuracy.
\item Data: we obtained $3{,}887$ of $16{,}577$ Fitzpatrick17k images; the inversion holds within each skin-type group.
\end{itemize}
Each point is given in full in Appendix~\ref{app:limits}.

\section{Conclusion}
Domain-adversarial training can make an OOD monitor rank held-out images from the aligned
domain and from unseen datasets as more in-distribution than the model's own test images.
Our experiments cover one dermatology source--target pair (ISIC$\to$PAD-UFES-20) and a
dual-encoder model with EfficientNet-B3 and DINOv2-S/14 backbones. In these settings the
interventions point to label shift between the aligned domains as the cause. The adversary moves
unfamiliar images toward the majority class, and the usual leakage probe does not detect
this. Three steps are cheap: check OOD detection on unseen sources after adaptation, measure
leakage within class, and correct for class priors. With a small labelled sample from the
target domain, the last step also reduced the problem in a post hoc analysis.

\clearpage
\bibliography{refs}

\appendix

\FloatBarrier
\section{Other alignment objectives and the single-encoder model}
\label{app:single}

All values are Mahalanobis, $k$-NN, cosine, MSP and energy AUROC on \texttt{\detokenize{pad_heldout}}
(image-level ISIC split, best-validation checkpoint, patient-clustered intervals), so they
are comparable with each other but not with the main tables.

\begin{table}[h]
\centering
\caption{Single-encoder DANN (EfficientNet-B3, one linear head and a domain head; five seeds at
$\lam\in\{0,2\}$, three elsewhere): Mahalanobis, $k$-NN and cosine AUROC; MSP and energy are in Table~\ref{tab:single-b}. Detection collapses to about chance from $\lam=0.25$ and
does not invert.}
\label{tab:single}
\begin{tabular}{rccc}
\toprule
$\lam$ & Mahalanobis & $k$-NN & cosine \\
\midrule
0 & 0.700 [0.683, 0.717] & 0.935 [0.924, 0.944] & 0.875 [0.861, 0.887] \\
0.25 & 0.539 [0.514, 0.564] & 0.548 [0.526, 0.571] & 0.530 [0.508, 0.553] \\
0.5 & 0.525 [0.499, 0.549] & 0.539 [0.516, 0.561] & 0.519 [0.498, 0.542] \\
1 & 0.555 [0.530, 0.581] & 0.541 [0.519, 0.562] & 0.517 [0.495, 0.539] \\
2 & 0.521 [0.494, 0.546] & 0.542 [0.520, 0.562] & 0.514 [0.491, 0.535] \\
4 & 0.512 [0.486, 0.538] & 0.514 [0.489, 0.539] & 0.490 [0.467, 0.512] \\
8 & 0.525 [0.502, 0.549] & 0.558 [0.536, 0.580] & 0.526 [0.505, 0.545] \\
\bottomrule
\end{tabular}
\end{table}

\begin{table}[h]
\centering
\caption{MSP and energy AUROC for the single-encoder DANN runs of Table~\ref{tab:single}.}
\label{tab:single-b}
\begin{tabular}{rcc}
\toprule
$\lam$ & MSP & energy \\
\midrule
0 & 0.857 [0.844, 0.868] & 0.901 [0.891, 0.910] \\
0.25 & 0.548 [0.529, 0.567] & 0.536 [0.515, 0.555] \\
0.5 & 0.543 [0.522, 0.563] & 0.543 [0.524, 0.561] \\
1 & 0.517 [0.497, 0.537] & 0.498 [0.479, 0.516] \\
2 & 0.540 [0.522, 0.559] & 0.529 [0.511, 0.547] \\
4 & 0.519 [0.498, 0.540] & 0.501 [0.481, 0.521] \\
8 & 0.566 [0.545, 0.585] & 0.551 [0.531, 0.570] \\
\bottomrule
\end{tabular}
\end{table}

\begin{table}[h]
\centering
\caption{Non-adversarial objectives on the single-encoder model, by weight (three seeds): CORAL~\cite{sun2016coral},
MMD, IRM~\cite{arjovsky2019} and GroupDRO~\cite{sagawa2020}. Mahalanobis, $k$-NN and cosine AUROC; MSP and energy are in Table~\ref{tab:obj-b}.
None inverts detection; MMD lowers it while keeping every score above $0.6$.}
\label{tab:obj}
\begin{tabular}{lrccc}
\toprule
objective & weight & Mahalanobis & $k$-NN & cosine \\
\midrule
ERM & -- & 0.834 [0.819, 0.849] & 0.940 [0.929, 0.949] & 0.888 [0.874, 0.900] \\
CORAL & 1 & 0.910 [0.899, 0.920] & 0.970 [0.962, 0.977] & 0.959 [0.949, 0.967] \\
CORAL & 100 & 0.998 [0.996, 1.000] & 0.998 [0.996, 1.000] & 0.999 [0.996, 1.000] \\
MMD & 1 & 0.811 [0.791, 0.827] & 0.930 [0.919, 0.940] & 0.853 [0.837, 0.866] \\
MMD & 100 & 0.724 [0.696, 0.751] & 0.791 [0.768, 0.812] & 0.668 [0.644, 0.690] \\
MMD & 10000 & 0.664 [0.650, 0.678] & 0.740 [0.725, 0.755] & 0.633 [0.617, 0.650] \\
IRM & 1 & 0.918 [0.905, 0.930] & 0.951 [0.940, 0.959] & 0.878 [0.865, 0.889] \\
IRM & 100 & 0.724 [0.713, 0.736] & 0.752 [0.738, 0.765] & 0.702 [0.690, 0.715] \\
GroupDRO & 1 & 0.860 [0.843, 0.875] & 0.941 [0.930, 0.949] & 0.842 [0.828, 0.856] \\
\bottomrule
\end{tabular}
\end{table}

\begin{table}[h]
\centering
\caption{MSP and energy AUROC for the objectives of Table~\ref{tab:obj}.}
\label{tab:obj-b}
\begin{tabular}{lrcc}
\toprule
objective & weight & MSP & energy \\
\midrule
ERM & -- & 0.826 [0.813, 0.838] & 0.823 [0.809, 0.836] \\
CORAL & 1 & 0.827 [0.814, 0.839] & 0.834 [0.821, 0.847] \\
CORAL & 100 & 0.944 [0.937, 0.951] & 0.629 [0.614, 0.644] \\
MMD & 1 & 0.815 [0.800, 0.828] & 0.804 [0.788, 0.819] \\
MMD & 100 & 0.729 [0.713, 0.745] & 0.663 [0.643, 0.684] \\
MMD & 10000 & 0.670 [0.650, 0.689] & 0.696 [0.678, 0.713] \\
IRM & 1 & 0.521 [0.498, 0.543] & 0.464 [0.440, 0.486] \\
IRM & 100 & 0.496 [0.482, 0.509] & 0.542 [0.528, 0.556] \\
GroupDRO & 1 & 0.646 [0.627, 0.664] & 0.581 [0.558, 0.603] \\
\bottomrule
\end{tabular}
\end{table}

MMD at weight $10{,}000$ reaches leakage $0.836$ only by reducing in-distribution balanced
accuracy to $0.337$, so it never reaches the invariance gradient reversal attains with the
classifier intact. On the dual-encoder model at matched held-out leakage, multi-kernel MMD
does invert detection on \texttt{\detokenize{pad_heldout}} (Section~\ref{sec:site}). IRM's low MSP and energy
values reflect a classifier that has collapsed (balanced accuracy $0.167$ at weight $100$),
not an inversion of the feature scores.

\paragraph{The A4 recipe.} With a $64$-dimensional latent, unweighted cross-entropy replaced
by a class-weighted loss and the last checkpoint (A4), detection again inverts at
$\lam=0.5$ and $\lam=2$ on \texttt{\detokenize{pad_heldout}} ($0.468$ $[0.440, 0.495]$; $0.452$
$[0.425, 0.478]$) and Fitzpatrick17k ($0.444$; $0.458$), with in-distribution balanced
accuracy unchanged ($0.520$, $0.520$, $0.510$). On \texttt{\detokenize{pad_heldout}} all five scores'
intervals lie below $0.5$; on Fitzpatrick17k $k$-NN ($0.521$) and energy ($0.516$) only
collapse. A plain single-encoder DANN collapses to chance ($0.51$--$0.56$, Table~\ref{tab:single}) without inverting.

\FloatBarrier
\section{The sweep on the other datasets, and the best-validation checkpoint}
\label{app:bestval}

\begin{table}[h]
\centering
\caption{The sweep of Table~\ref{tab:dial} on the other unseen datasets: Mahalanobis AUROC, mean $\pm$ s.d.\ over
five seeds, last checkpoint; $k$: seeds whose interval lies below $0.5$. Bold: inversion criterion met.}
\label{tab:dialrest}
\begin{tabular}{rcccccc}
\toprule
$\lam$ & MED-NODE & $k$ & SD-198 & $k$ & SCIN & $k$ \\
\midrule
0 & $0.559\pm0.019$ & 0/5 & $0.708\pm0.019$ & 0/5 & $0.723\pm0.018$ & 0/5 \\
0.25 & $\mathbf{0.308\pm0.029}$ & 5/5 & $\mathbf{0.383\pm0.036}$ & 5/5 & $0.547\pm0.027$ & 0/5 \\
0.5 & $\mathbf{0.309\pm0.031}$ & 5/5 & $\mathbf{0.351\pm0.039}$ & 5/5 & $0.529\pm0.038$ & 0/5 \\
1 & $\mathbf{0.319\pm0.018}$ & 5/5 & $\mathbf{0.368\pm0.046}$ & 5/5 & $0.528\pm0.037$ & 0/5 \\
2 & $\mathbf{0.288\pm0.027}$ & 5/5 & $\mathbf{0.376\pm0.026}$ & 5/5 & $0.551\pm0.039$ & 0/5 \\
4 & $\mathbf{0.300\pm0.039}$ & 5/5 & $\mathbf{0.330\pm0.049}$ & 5/5 & $0.499\pm0.046$ & 3/5 \\
8 & $\mathbf{0.294\pm0.043}$ & 5/5 & $\mathbf{0.347\pm0.030}$ & 5/5 & $0.536\pm0.028$ & 0/5 \\
\bottomrule
\end{tabular}
\end{table}

\begin{table}[h]
\centering
\caption{Mahalanobis AUROC on \texttt{\detokenize{pad_heldout}} at the best-validation checkpoint for the runs of Table~\ref{tab:dial} (mean $\pm$ s.d., five seeds), for comparison; the main tables use the last checkpoint.}
\label{tab:bestval}
\begin{tabular}{rc}
\toprule
$\lam$ & \texttt{\detokenize{pad_heldout}} (best-val) \\
\midrule
0 & $0.808\pm0.027$ \\
0.25 & $0.525\pm0.121$ \\
0.5 & $0.426\pm0.008$ \\
1 & $0.387\pm0.016$ \\
2 & $0.403\pm0.028$ \\
4 & $0.433\pm0.020$ \\
8 & $0.454\pm0.044$ \\
\bottomrule
\end{tabular}
\end{table}

\FloatBarrier
\section{Label-shift intervention: full results}
\label{app:shift}

Main recipe, last checkpoint; one degraded shift-$0\%$ run (in-distribution balanced accuracy
$0.139$) is excluded. $k/n$: seeds whose interval lies below $0.5$.

\begin{table}[h]
\centering
\caption{Mahalanobis AUROC by the class mix seen by the adversary. Shift $50\%$: five seeds.}
\label{tab:shiftfull}
\begin{tabular}{llrccll}
\toprule
set & shift & $\lam$ & mean $\pm$ s.d. & $95\%$ CI & $k/n$ & inverted \\
\midrule
\texttt{\detokenize{pad_heldout}} & 100\% & 0 & 0.825\,$\pm$\,0.022 & [0.810, 0.839] & 0/5 & not met \\
\texttt{\detokenize{pad_heldout}} & 100\% & 0.5 & 0.361\,$\pm$\,0.029 & [0.338, 0.383] & 5/5 & met \\
\texttt{\detokenize{pad_heldout}} & 50\% & 0.5 & 0.486\,$\pm$\,0.047 & [0.463, 0.508] & 3/5 & not met \\
\texttt{\detokenize{pad_heldout}} & 0\% & 0.5 & 0.498\,$\pm$\,0.025 & [0.478, 0.517] & 0/5 & not met \\
\texttt{\detokenize{pad_heldout}} & 100\% & 2 & 0.368\,$\pm$\,0.017 & [0.344, 0.391] & 5/5 & met \\
\texttt{\detokenize{pad_heldout}} & 50\% & 2 & 0.469\,$\pm$\,0.027 & [0.448, 0.490] & 4/5 & met \\
\texttt{\detokenize{pad_heldout}} & 0\% & 2 & 0.458\,$\pm$\,0.003 & [0.438, 0.478] & 4/4 & met \\
Fitzpatrick17k & 100\% & 0 & 0.712\,$\pm$\,0.013 & [0.698, 0.725] & 0/5 & not met \\
Fitzpatrick17k & 100\% & 0.5 & 0.385\,$\pm$\,0.023 & [0.373, 0.398] & 5/5 & met \\
Fitzpatrick17k & 50\% & 0.5 & 0.455\,$\pm$\,0.115 & [0.443, 0.468] & 4/5 & met \\
Fitzpatrick17k & 0\% & 0.5 & 0.672\,$\pm$\,0.046 & [0.661, 0.684] & 0/5 & not met \\
Fitzpatrick17k & 100\% & 2 & 0.340\,$\pm$\,0.065 & [0.328, 0.352] & 5/5 & met \\
Fitzpatrick17k & 50\% & 2 & 0.457\,$\pm$\,0.062 & [0.444, 0.470] & 3/5 & met \\
Fitzpatrick17k & 0\% & 2 & 0.691\,$\pm$\,0.031 & [0.680, 0.702] & 0/4 & not met \\
MED-NODE & 100\% & 0 & 0.559\,$\pm$\,0.019 & [0.531, 0.587] & 0/5 & not met \\
MED-NODE & 100\% & 0.5 & 0.310\,$\pm$\,0.055 & [0.284, 0.337] & 5/5 & met \\
MED-NODE & 50\% & 0.5 & 0.312\,$\pm$\,0.051 & [0.282, 0.344] & 5/5 & met \\
MED-NODE & 0\% & 0.5 & 0.525\,$\pm$\,0.050 & [0.497, 0.554] & 1/5 & not met \\
MED-NODE & 100\% & 2 & 0.298\,$\pm$\,0.032 & [0.271, 0.326] & 5/5 & met \\
MED-NODE & 50\% & 2 & 0.322\,$\pm$\,0.054 & [0.294, 0.353] & 5/5 & met \\
MED-NODE & 0\% & 2 & 0.541\,$\pm$\,0.027 & [0.512, 0.572] & 0/4 & not met \\
SD-198 & 100\% & 0 & 0.708\,$\pm$\,0.019 & [0.695, 0.722] & 0/5 & not met \\
SD-198 & 100\% & 0.5 & 0.365\,$\pm$\,0.029 & [0.353, 0.377] & 5/5 & met \\
SD-198 & 50\% & 0.5 & 0.428\,$\pm$\,0.104 & [0.417, 0.439] & 4/5 & met \\
SD-198 & 0\% & 0.5 & 0.664\,$\pm$\,0.058 & [0.653, 0.675] & 0/5 & not met \\
SD-198 & 100\% & 2 & 0.325\,$\pm$\,0.069 & [0.315, 0.336] & 5/5 & met \\
SD-198 & 50\% & 2 & 0.432\,$\pm$\,0.047 & [0.421, 0.444] & 4/5 & met \\
SD-198 & 0\% & 2 & 0.694\,$\pm$\,0.031 & [0.683, 0.704] & 0/4 & not met \\
SCIN & 100\% & 0 & 0.723\,$\pm$\,0.018 & [0.710, 0.736] & 0/5 & not met \\
SCIN & 100\% & 0.5 & 0.534\,$\pm$\,0.015 & [0.521, 0.547] & 0/5 & not met \\
SCIN & 50\% & 0.5 & 0.567\,$\pm$\,0.080 & [0.555, 0.579] & 1/5 & not met \\
SCIN & 0\% & 0.5 & 0.718\,$\pm$\,0.036 & [0.708, 0.729] & 0/5 & not met \\
SCIN & 100\% & 2 & 0.519\,$\pm$\,0.073 & [0.507, 0.532] & 1/5 & not met \\
SCIN & 50\% & 2 & 0.583\,$\pm$\,0.043 & [0.571, 0.595] & 0/5 & not met \\
SCIN & 0\% & 2 & 0.732\,$\pm$\,0.035 & [0.722, 0.742] & 0/4 & not met \\
\bottomrule
\end{tabular}
\end{table}

The regression uses one point per run ($n=79$; $80$ runs with one degraded run excluded): Mahalanobis AUROC on label-shift level
(coded $0$, $0.5$, $1$), unweighted leakage and recipe. Intervals come from a wild cluster
bootstrap with Webb weights over the $16$ recipe $\times$ $\lam$ $\times$ shift cells ($2{,}000$ draws).
The shift coefficient is identified only from the $6$ cells of Table~\ref{tab:shift} that vary the shift level
($2$ values of $\lam$ $\times$ $3$ shift levels, $29$ runs); A4 and the Table~\ref{tab:dial} runs only extend the leakage range at shift $100\%$.
The regression therefore supports the label-shift explanation in the settings tried and is not
an independent causal test.

\begin{table}[h]
\centering
\caption{Label-shift coefficient at fixed leakage. The variance inflation factors of leakage and recipe are
$1.03$ in every row, and the shift coefficient is identifiable in every row.}
\label{tab:reg}
\begin{tabular}{lrccl}
\toprule
set & $n$ & coefficient & $95\%$ CI & excludes 0 \\
\midrule
Fitzpatrick17k & 79 & -0.167 & [-0.217, -0.116] & yes \\
MED-NODE & 79 & -0.108 & [-0.150, -0.065] & yes \\
SD-198 & 79 & -0.173 & [-0.222, -0.124] & yes \\
\texttt{\detokenize{pad_heldout}} (not counted) & 79 & 0.034 & [-0.062, 0.126] & no \\
\bottomrule
\end{tabular}
\end{table}

\paragraph{Intervention by level.} Changing the class mix of the ISIC images the adversary sees
switches the inversion on unseen domains on and off (Table~\ref{tab:shift}). At $\lam=2$, with
the adversary's ISIC images resampled to PAD's class mix (shift $0\%$), Mahalanobis AUROC is
$0.691$ on Fitzpatrick17k, $0.541$ on MED-NODE and $0.694$ on SD-198, none inverted; with
ISIC's own mix (shift $100\%$) it is $0.340$, $0.298$ and $0.325$, inverted in every seed.
Paired by seed, removing the label shift raises AUROC by $0.361$, $0.243$ and $0.372$. The
intermediate level falls between the two on Fitzpatrick17k ($0.455$ at $\lam=0.5$, $0.457$ at
$\lam=2$) and SD-198 ($0.428$, $0.432$); on MED-NODE it is already as low as full shift
($0.312$, $0.322$). At shift $50\%$ the inversion criterion is met on all three labelled unseen datasets at both $\lam=0.5$ and $\lam=2$ (Fitzpatrick17k $4/5$ and $3/5$ seeds, MED-NODE $5/5$ and $5/5$, SD-198 $4/5$ and $4/5$); \texttt{\detokenize{pad_heldout}} meets it at $\lam=2$ ($0.469$ $[0.448, 0.490]$, $4/5$) but not at $\lam=0.5$ (interval upper bound $0.508$). On \texttt{\detokenize{pad_heldout}}, the adversary's own target domain, a mild inversion
remains without label shift ($0.458$; paired difference $+0.093$). One of five shift-$0\%$
runs collapsed (in-distribution balanced accuracy $0.139$) and is excluded.

\paragraph{Matched leakage.} Removing label shift (shift $0\%$) also leaves more domain information in the
latent (all-PAD leakage $0.791$ vs $0.634$), so the intervention alone does not separate label shift
from depth of invariance; the regression above (Table~\ref{tab:reg}) adjusts for leakage. Comparing runs at equal leakage across recipes
(A4 at shift $100\%$, leakage $0.78$, against the main recipe at shift $0\%$, leakage $0.79$)
gives the same direction ($+0.23$ to $+0.26$).

\FloatBarrier
\section{Six-class control}
\label{app:sixclass}
Shift $0\%$ removes DF and VASC from the adversary's ISIC stream as well as changing the priors. The
six-class control removes only DF and VASC and renormalises ISIC's priors over the six shared classes
(MEL $0.182$, NV $0.518$, BCC $0.134$, AK $0.035$, BKL $0.106$, SCC $0.025$); the classification loss still uses
all eight classes and PAD labels are not used. Recovery is (six-class $-$ shift $100\%$) / (shift $0\%$ $-$
shift $100\%$) from the seed means. We read class support as not being the
driver if, at $\lam=2$, the inversion criterion is met on at least two of the three labelled unseen
datasets and recovery is below $0.25$ on each of them. The criterion is met on all three and recovery is $0.037$--$0.063$;
$\lam=0.5$ points the same way. No six-class run was degraded (in-distribution balanced accuracy
$0.467\pm0.010$ at $\lam=2$, $0.470\pm0.010$ at $\lam=0.5$).

\begin{table}[htbp]
\centering
\caption{Six-class control: Mahalanobis AUROC (mean $\pm$ sd over seeds $42$, $52$, $62$, $72$, $82$; main recipe,
last checkpoint). References are the runs of Table~\ref{tab:shift}; shift $0\%$ at $\lam=2$ has four seeds after
excluding the degraded run. \texttt{\detokenize{pad_heldout}} and SCIN are reported but not counted.}
\label{tab:sixclass}
\begin{tabular}{rlcccc}
\toprule
$\lam$ & OOD set & six-class & shift $100\%$ & shift $0\%$ & recovery \\
\midrule
2 & \texttt{\detokenize{pad_heldout}} & $0.372\pm0.034$ & $0.368\pm0.017$ & $0.458\pm0.003$ & $0.050$ \\
2 & Fitzpatrick17k & $0.362\pm0.032$ & $0.340\pm0.065$ & $0.691\pm0.031$ & $0.063$ \\
2 & MED-NODE & $0.312\pm0.050$ & $0.298\pm0.032$ & $0.541\pm0.027$ & $0.058$ \\
2 & SD-198 & $0.339\pm0.039$ & $0.325\pm0.069$ & $0.694\pm0.031$ & $0.037$ \\
2 & SCIN & $0.496\pm0.045$ & $0.519\pm0.073$ & $0.732\pm0.035$ & $-0.108$ \\
0.5 & \texttt{\detokenize{pad_heldout}} & $0.374\pm0.037$ & $0.361\pm0.029$ & $0.498\pm0.025$ & $0.101$ \\
0.5 & Fitzpatrick17k & $0.394\pm0.043$ & $0.385\pm0.023$ & $0.672\pm0.046$ & $0.031$ \\
0.5 & MED-NODE & $0.332\pm0.036$ & $0.310\pm0.055$ & $0.525\pm0.050$ & $0.103$ \\
0.5 & SD-198 & $0.384\pm0.051$ & $0.365\pm0.029$ & $0.664\pm0.058$ & $0.063$ \\
0.5 & SCIN & $0.557\pm0.034$ & $0.534\pm0.015$ & $0.718\pm0.036$ & $0.121$ \\
\bottomrule
\end{tabular}
\end{table}

\FloatBarrier
\section{Fixed images, reweighted adversary loss}
\label{app:reweight}

Resampling the adversary's ISIC stream (Table~\ref{tab:shift}) changes both the class priors the
adversary aligns and the images it sees. To separate the two, we kept the image schedule of every
stream unchanged for each seed and reweighted only the ISIC term of the domain loss, by
$w_c=\pi^{\mathrm{req}}_c/\pi^{\mathrm{ISIC}}_c$ normalised to mean one over the stream. The requested
mix $\pi^{\mathrm{req}}$ is ISIC's own (prior $100\%$), PAD's (prior $0\%$, computed from the
\texttt{\detokenize{pad_adv}} labels at the start of training) or their midpoint (prior $50\%$). PAD has
no DF or VASC, so these two classes get weight zero at prior $0\%$. The classification loss is
unchanged and no per-image PAD label enters any loss. The implementation differs from the IWDAN runs of
Appendix~\ref{app:prior}, so the two sets of results are not directly comparable. Main recipe, last
checkpoint, seeds $\{42,52,62,72,82\}$ in every cell; no run was degraded. At prior $100\%$ every weight
is one, so these runs repeat the shift-$100\%$ runs of Table~\ref{tab:shift}; per-seed results agree
exactly at $\lam\in\{0.5,2\}$. The $\lam=0$ models were retrained for this comparison and differ from
the $\lam=0$ row of Table~\ref{tab:shift} by run-to-run variation (Fitzpatrick17k $0.728$ against $0.712$);
they are the reference for all three prior levels.

\begin{table}[htbp]
\centering
\caption{Fixed images, reweighted adversary loss: Mahalanobis AUROC, mean $\pm$ s.d.\ over five seeds.
Prior: class mix the ISIC term of the domain loss is reweighted to ($100\%$: ISIC's; $0\%$: PAD's).
Leakage: linear probe on ISIC test against all of PAD, as in Table~\ref{tab:shift}. ID: in-distribution
balanced accuracy. Bold: inversion criterion met (intervals in Table~\ref{tab:reweightci}). The other unseen datasets are in Table~\ref{tab:reweight-b}.}
\label{tab:reweight}
\begin{tabular}{rlcccc}
\toprule
$\lam$ & prior & leakage & ID bal.\ acc & \texttt{\detokenize{pad_heldout}} & Fitzpatrick17k \\
\midrule
0 & -- & $0.911$ & $0.490\pm0.009$ & $0.806\pm0.035$ & $0.728\pm0.050$ \\
0.5 & 100\% & $0.628$ & $0.483\pm0.013$ & $\mathbf{0.361\pm0.029}$ & $\mathbf{0.385\pm0.023}$ \\
0.5 & 50\% & $0.621$ & $0.486\pm0.007$ & $0.488\pm0.032$ & $\mathbf{0.458\pm0.076}$ \\
0.5 & 0\% & $0.758$ & $0.483\pm0.005$ & $0.592\pm0.026$ & $0.657\pm0.031$ \\
2 & 100\% & $0.634$ & $0.486\pm0.012$ & $\mathbf{0.368\pm0.017}$ & $\mathbf{0.340\pm0.065}$ \\
2 & 50\% & $0.630$ & $0.473\pm0.020$ & $0.494\pm0.025$ & $\mathbf{0.434\pm0.055}$ \\
2 & 0\% & $0.757$ & $0.476\pm0.010$ & $0.595\pm0.019$ & $0.661\pm0.032$ \\
\bottomrule
\end{tabular}
\end{table}

\begin{table}[htbp]
\centering
\caption{MED-NODE, SD-198 and SCIN for the runs of Table~\ref{tab:reweight}: Mahalanobis AUROC, mean $\pm$ s.d.\ over five seeds. Bold: inversion criterion met.}
\label{tab:reweight-b}
\begin{tabular}{rlccc}
\toprule
$\lam$ & prior & MED-NODE & SD-198 & SCIN \\
\midrule
0 & -- & $0.589\pm0.025$ & $0.722\pm0.055$ & $0.714\pm0.046$ \\
0.5 & 100\% & $\mathbf{0.310\pm0.055}$ & $\mathbf{0.365\pm0.029}$ & $0.534\pm0.015$ \\
0.5 & 50\% & $\mathbf{0.332\pm0.050}$ & $\mathbf{0.447\pm0.070}$ & $0.572\pm0.070$ \\
0.5 & 0\% & $0.505\pm0.074$ & $0.640\pm0.034$ & $0.678\pm0.049$ \\
2 & 100\% & $\mathbf{0.298\pm0.032}$ & $\mathbf{0.325\pm0.069}$ & $0.519\pm0.073$ \\
2 & 50\% & $\mathbf{0.323\pm0.048}$ & $\mathbf{0.436\pm0.067}$ & $0.548\pm0.066$ \\
2 & 0\% & $0.510\pm0.034$ & $0.657\pm0.035$ & $0.689\pm0.030$ \\
\bottomrule
\end{tabular}
\end{table}

\begin{table}[htbp]
\centering
\caption{Intervals for Table~\ref{tab:reweight}: $95\%$ cluster-bootstrap interval of the seed-mean
Mahalanobis AUROC and the number of seeds whose own interval lies below $0.5$ (SD-198 and SCIN: Table~\ref{tab:reweightci-b}). The intervals reflect
image sampling, not variation between seeds.}
\label{tab:reweightci}
\begin{tabular}{rlccc}
\toprule
$\lam$ & prior & \texttt{\detokenize{pad_heldout}} & Fitzpatrick17k & MED-NODE \\
\midrule
0 & -- & [0.791, 0.820] 0/5 & [0.715, 0.741] 0/5 & [0.561, 0.617] 0/5 \\
0.5 & 100\% & [0.338, 0.383] 5/5 & [0.373, 0.398] 5/5 & [0.284, 0.337] 5/5 \\
0.5 & 50\% & [0.466, 0.510] 1/5 & [0.446, 0.471] 4/5 & [0.304, 0.360] 5/5 \\
0.5 & 0\% & [0.574, 0.611] 0/5 & [0.644, 0.669] 0/5 & [0.476, 0.533] 2/5 \\
2 & 100\% & [0.344, 0.391] 5/5 & [0.328, 0.352] 5/5 & [0.271, 0.326] 5/5 \\
2 & 50\% & [0.472, 0.516] 1/5 & [0.421, 0.447] 4/5 & [0.296, 0.353] 5/5 \\
2 & 0\% & [0.578, 0.613] 0/5 & [0.649, 0.673] 0/5 & [0.479, 0.541] 1/5 \\
\bottomrule
\end{tabular}
\end{table}

\begin{table}[htbp]
\centering
\caption{Intervals for Table~\ref{tab:reweight-b}, as in Table~\ref{tab:reweightci}.}
\label{tab:reweightci-b}
\begin{tabular}{rlcc}
\toprule
$\lam$ & prior & SD-198 & SCIN \\
\midrule
0 & -- & [0.709, 0.735] 0/5 & [0.701, 0.727] 0/5 \\
0.5 & 100\% & [0.353, 0.377] 5/5 & [0.521, 0.547] 0/5 \\
0.5 & 50\% & [0.436, 0.459] 4/5 & [0.559, 0.585] 0/5 \\
0.5 & 0\% & [0.628, 0.653] 0/5 & [0.666, 0.690] 0/5 \\
2 & 100\% & [0.315, 0.336] 5/5 & [0.507, 0.532] 1/5 \\
2 & 50\% & [0.424, 0.447] 5/5 & [0.536, 0.560] 1/5 \\
2 & 0\% & [0.645, 0.669] 0/5 & [0.677, 0.701] 0/5 \\
\bottomrule
\end{tabular}
\end{table}

With PAD's priors no set meets the inversion criterion at either $\lam$. Paired by seed, AUROC rises
over prior $100\%$ by $0.272\pm0.046$ and $0.321\pm0.079$ on Fitzpatrick17k ($\lam=0.5$ and $2$),
$0.194\pm0.041$ and $0.211\pm0.041$ on MED-NODE, $0.275\pm0.056$ and $0.332\pm0.085$ on SD-198, and
$0.232\pm0.036$ and $0.227\pm0.024$ on \texttt{\detokenize{pad_heldout}}. MED-NODE only reaches chance
($0.505$ and $0.510$). The midpoint falls in between, and Fitzpatrick17k, MED-NODE and SD-198 still meet
the criterion there, as at shift $50\%$. Unlike resampling, reweighting also brings
\texttt{\detokenize{pad_heldout}} above chance ($0.592$ and $0.595$, against $0.498$ and $0.458$ at
shift $0\%$). All-PAD leakage is higher with PAD's priors ($0.758$ and $0.757$ against $0.628$ and $0.634$), as
it is under resampling, so these runs do not separate the priors from the depth of invariance.
Reweighting also changes the variance of the adversary's gradients, so the two protocols are not
equivalent; the conclusion that the priors rather than the images matter holds within this protocol.

\paragraph{Initialisation from ERM.} To ask whether a more accurate model still inverts, we also
initialised both encoders of the dual model from the seed-matched ERM EfficientNet-B3 backbone (heads
random; $\lam\in\{0,2\}$, prior $100\%$, same five seeds). Accuracy did not improve: in-distribution
balanced accuracy was $0.491\pm0.008$ at $\lam=0$ and $0.484\pm0.014$ at $\lam=2$, below ERM minus $0.03$
($0.528$), with leakage $0.921\pm0.008$ and $0.649\pm0.021$ on the probe of Table~\ref{tab:reweight}.
These runs therefore do not answer the question, and we do not interpret their detection results.

\paragraph{Class-macro AUROC.} The pooled AUROC weights each ID class by its share of the test set
(Section~\ref{sec:mechanism}), so nevus dominates it. Table~\ref{tab:reweightmacro} gives the unweighted
mean of $\mathrm{AUROC}_c$ over the eight ID classes for the same runs. Before adaptation this is near
chance on Fitzpatrick17k ($0.502$), SD-198 ($0.496$) and SCIN ($0.482$) and below it on MED-NODE
($0.355$). OOD images already score as more familiar than the ID test images of the rare classes
(Fitzpatrick17k: $0.31$--$0.35$ for AK, DF, VASC and SCC), though not than nevus ($0.87$). DANN at prior
$100\%$ brings the macro value down to $0.15$--$0.22$ on \texttt{\detokenize{pad_heldout}} and the
three labelled unseen sets. With PAD's priors it comes back to $0.456$ and $0.463$ on Fitzpatrick17k
($\lam=0.5$ and $2$) and $0.31$--$0.32$ on MED-NODE, near the $\lam=0$ level but still below $0.5$.
So the correction restores roughly what the monitor had before adaptation, and per class that was
already weak. The class-level picture is less favourable than the pooled one.

\begin{table}[htbp]
\centering
\caption{Class-macro Mahalanobis AUROC (unweighted mean over the eight ID classes of OOD images against
the ID test images of each class) for the runs of Table~\ref{tab:reweight}; mean $\pm$ s.d.\ over five seeds. SD-198 and SCIN: Table~\ref{tab:reweightmacro-b}.}
\label{tab:reweightmacro}
\begin{tabular}{rlccc}
\toprule
$\lam$ & prior & \texttt{\detokenize{pad_heldout}} & Fitzpatrick17k & MED-NODE \\
\midrule
0 & -- & $0.603\pm0.053$ & $0.502\pm0.062$ & $0.355\pm0.030$ \\
0.5 & 100\% & $0.213\pm0.021$ & $0.216\pm0.015$ & $0.153\pm0.037$ \\
0.5 & 50\% & $0.319\pm0.032$ & $0.282\pm0.078$ & $0.172\pm0.033$ \\
0.5 & 0\% & $0.398\pm0.016$ & $0.456\pm0.038$ & $0.313\pm0.068$ \\
2 & 100\% & $0.222\pm0.009$ & $0.188\pm0.040$ & $0.148\pm0.016$ \\
2 & 50\% & $0.324\pm0.030$ & $0.267\pm0.037$ & $0.174\pm0.037$ \\
2 & 0\% & $0.400\pm0.018$ & $0.463\pm0.039$ & $0.318\pm0.029$ \\
\bottomrule
\end{tabular}
\end{table}

\begin{table}[htbp]
\centering
\caption{Class-macro Mahalanobis AUROC on SD-198 and SCIN for the runs of Table~\ref{tab:reweightmacro}.}
\label{tab:reweightmacro-b}
\begin{tabular}{rlcc}
\toprule
$\lam$ & prior & SD-198 & SCIN \\
\midrule
0 & -- & $0.496\pm0.069$ & $0.482\pm0.056$ \\
0.5 & 100\% & $0.200\pm0.021$ & $0.331\pm0.015$ \\
0.5 & 50\% & $0.274\pm0.070$ & $0.371\pm0.077$ \\
0.5 & 0\% & $0.442\pm0.039$ & $0.478\pm0.055$ \\
2 & 100\% & $0.178\pm0.045$ & $0.325\pm0.051$ \\
2 & 50\% & $0.269\pm0.047$ & $0.356\pm0.051$ \\
2 & 0\% & $0.464\pm0.041$ & $0.491\pm0.037$ \\
\bottomrule
\end{tabular}
\end{table}

\FloatBarrier
\section{BCN$\to$HAM: label shift without DANN (post hoc)}
\label{app:site}

ISIC~2019 includes images from BCN20000, Hospital Cl\'inic Barcelona
(BCN)~\cite{combalia2019}, from HAM10000 (HAM)~\cite{tschandl2018} and from Memorial Sloan Kettering, all dermoscopic. Training on BCN with a lesion-disjoint held-out part of HAM as the OOD set,
Mahalanobis AUROC is $0.369$ $[0.337, 0.402]$ at $\lam=0$, below chance in all three seeds,
while $k$-NN gives $0.658$ $[0.626, 0.688]$. The reverse direction (HAM$\to$BCN) gives $0.846$.

\begin{table}[h]
\centering
\caption{BCN$\to$HAM at $\lam=0$ (three seeds, lesion-clustered intervals). Class-matched:
HAM images of class $c$ against BCN test images of class $c$. Dispersion: median squared
Mahalanobis distance to the image's own class centroid, HAM over BCN. Reweighted: HAM reweighted to
BCN's class mix. $^\dagger$Only $10$ BCN test images; below the $20$-image minimum, so not read.}
\label{tab:bcnham}
\begin{tabular}{lrrccc}
\toprule
 & BCN test & HAM & class-matched & class-matched & dispersion \\
class & share & share & Mahalanobis & $k$-NN & ratio \\
\midrule
MEL & 0.222 & 0.118 & 0.443 [0.362, 0.527] & 0.620 [0.540, 0.693] & 0.92 \\
NV & 0.306 & 0.667 & 0.483 [0.418, 0.546] & 0.639 [0.584, 0.693] & 0.97 \\
BCC & 0.215 & 0.052 & 0.498 [0.437, 0.561] & 0.656 [0.585, 0.729] & 0.99 \\
AK & 0.077 & 0.011 & 0.685 [0.570, 0.792] & 0.595 [0.447, 0.733] & 1.20 \\
BKL & 0.109 & 0.108 & 0.526 [0.445, 0.615] & 0.623 [0.542, 0.705] & 1.01 \\
DF & 0.021 & 0.012 & 0.577 [0.360, 0.768] & 0.717 [0.593, 0.852] & 1.05 \\
VASC$^\dagger$ & 0.008 & 0.011 & 0.616 [0.380, 0.773] & 0.325 [0.023, 0.606] & 1.09 \\
SCC & 0.042 & 0.020 & 0.407 [0.275, 0.528] & 0.714 [0.594, 0.826] & 0.90 \\
\midrule
\multicolumn{3}{l}{pooled} & 0.369 [0.337, 0.402] & 0.658 [0.626, 0.688] &  \\
\multicolumn{3}{l}{pooled, reweighted} & 0.489 [0.453, 0.524] &  &  \\
\bottomrule
\end{tabular}
\end{table}

Reweighting HAM to BCN's class mix recovers $92\%$ of the distance to $0.5$, no class-matched
Mahalanobis interval lies wholly below $0.5$, and dispersion ratios are close to one. The inversion is therefore
a label-shift effect on the pooled score; we cannot exclude a small within-class
contribution.

\FloatBarrier
\section{Domain-direction analysis}
\label{app:domain}

For each OOD image, the domain score is its projection on a linear ISIC-versus-\texttt{\detokenize{pad_adv}}
classifier fitted on the $\lam=0$ model's features; the pull is the decrease in its
Mahalanobis distance to the nearest ID centroid, normalised by the median ID distance of each
run, from $\lam=0$ to $\lam=2$ (matched seeds). The orthogonal control uses the magnitude of
the deviation orthogonal to the domain direction. The placebo replaces the $\lam=2$ model
with a $\lam=0$ model of a different seed.

\begin{table}[h]
\centering
\caption{Spearman correlation between domain score and pull (latent $z_\ell^{\mathrm{norm}}$),
and the excess over the seed placebo with its paired-bootstrap interval below. Backbone: pre-projection features.}
\label{tab:domain}
\begin{tabular}{lccccc}
\toprule
 & & & placebo & excess & excess \\
set & $\rho_{\mathrm{dom}}$ & $\rho_{\mathrm{orth}}$ & $\rho_{\mathrm{dom}}$ & (latent) & (backbone) \\
\midrule
\texttt{\detokenize{pad_heldout}} & $+0.344$ & $-0.068$ & $+0.288$ & $+0.057$ & $+0.331$ \\
 & & & & [$+0.007$, $+0.105$] & [$+0.283$, $+0.374$] \\
Fitzpatrick17k & $+0.419$ & $-0.066$ & $+0.205$ & $+0.214$ & $+0.383$ \\
 & & & & [$+0.196$, $+0.232$] & [$+0.364$, $+0.400$] \\
MED-NODE & $+0.433$ & $-0.144$ & $+0.106$ & $+0.327$ & $+0.349$ \\
 & & & & [$+0.243$, $+0.407$] & [$+0.256$, $+0.432$] \\
SD-198 & $+0.467$ & $-0.030$ & $+0.203$ & $+0.264$ & $+0.449$ \\
 & & & & [$+0.250$, $+0.278$] & [$+0.436$, $+0.461$] \\
SCIN & $+0.333$ & $+0.021$ & $+0.150$ & $+0.183$ & $+0.239$ \\
 & & & & [$+0.172$, $+0.193$] & [$+0.227$, $+0.251$] \\
\bottomrule
\end{tabular}
\end{table}

Across $\lam$ (cross-seed design), the correlation is already present at $\lam=0.25$ and is
slightly larger at $\lam=2$ on four of five sets (differences $0.02$--$0.08$). On the two
BCN/HAM directions, the orthogonal deviation also predicts the pull, so the pattern is
specific to the cross-modality setting.

\FloatBarrier
\section{Held-out domain probes}
\label{app:probes}

\begin{table}[h]
\centering
\caption{Domain probes (main recipe, best-validation checkpoint, five seeds; the main tables use the last checkpoint). The first column
includes PAD images the adversary trained on.}
\label{tab:probesfull}
\begin{tabular}{rcccc}
\toprule
$\lam$ & all of PAD (earlier work) & held-out linear & held-out MLP & held-out $k$-NN \\
\midrule
0 & 0.927 & 0.827 & 0.921 & 0.935 \\
0.25 & 0.614 & 0.538 & 0.547 & 0.586 \\
0.5 & 0.581 & 0.506 & 0.500 & 0.548 \\
1 & 0.563 & 0.504 & 0.500 & 0.560 \\
2 & 0.555 & 0.502 & 0.500 & 0.578 \\
4 & 0.636 & 0.516 & 0.500 & 0.570 \\
8 & 0.663 & 0.550 & 0.523 & 0.608 \\
\bottomrule
\end{tabular}
\end{table}

In the A4 recipe, the held-out linear and MLP probes still read the domain at $\lam\in\{0.5,2\}$
($0.66$--$0.71$) although detection inverts, so inversion does not require chance-level
leakage. At $\lam=0.25$ in the main recipe (observation after the fact, $n=5$), the one seed
whose held-out probe still reads the domain ($0.67$) does not invert on any set, three of the
four seeds at chance invert on all four, and one inverts only on MED-NODE.

\FloatBarrier
\section{Importance-weighted alignment by prior estimate}
\label{app:prior}

\begin{table}[h]
\centering
\caption{IWDAN at $\lam=2$ and $\lam=0.5$ (main recipe, last checkpoint, five seeds) by how the target class
priors are obtained: none (DANN without weighting, the shift-$100\%$ runs of Table~\ref{tab:shift}), estimated online
without labels, from $50$ labelled images, or the true priors. TV: total variation from the true \texttt{\detokenize{pad_adv}} priors. Leakage:
unweighted linear probe on ISIC test against all of PAD; within-class: held-out within-class probe. Last four columns: Mahalanobis AUROC.}
\label{tab:prior}
\begin{tabular}{lcccccccc}
\toprule
 & & ID & & within- & & & & \\
priors & TV & bal.\ acc & leakage & class & \texttt{pad} & Fitz & MED & SD \\
\midrule
\multicolumn{9}{l}{$\lam=2$} \\
none (DANN) & -- & $0.48$ & $0.634$ & $0.618$ & $0.368$ & $0.340$ & $0.298$ & $0.325$ \\
online & $0.43$--$0.55$ & $0.48$ & $0.642$ & $0.597$ & $0.513$ & $0.508$ & $0.350$ & $0.488$ \\
50 labels & $0.10$--$0.14$ & $0.39$ & $0.806$ & $0.583$ & $0.619$ & $0.741$ & $0.606$ & $0.734$ \\
true & $0$ & $0.40$ & $0.780$ & $0.576$ & $0.647$ & $0.717$ & $0.563$ & $0.693$ \\
\midrule
\multicolumn{9}{l}{$\lam=0.5$} \\
none (DANN) & -- & $0.48$ & $0.628$ & $0.618$ & $0.361$ & $0.385$ & $0.310$ & $0.365$ \\
online & $0.38$--$0.47$ & $0.48$ & $0.665$ & $0.588$ & $0.667$ & $0.633$ & $0.447$ & $0.607$ \\
50 labels & $0.10$--$0.14$ & $0.39$ & $0.790$ & $0.584$ & $0.665$ & $0.741$ & $0.642$ & $0.714$ \\
true & $0$ & $0.40$ & $0.760$ & $0.562$ & $0.680$ & $0.742$ & $0.622$ & $0.741$ \\
\bottomrule
\end{tabular}
\end{table}

Conditional variants stay inverted
(last checkpoint, five seeds unless noted): CDAN $0.378$ / $0.420$ (\texttt{\detokenize{pad_heldout}} /
Fitzpatrick17k) at $\lam=2$ and $0.372$ / $0.403$ at $\lam=0.5$; IWCDAN $0.360$ /
$0.384$ at $\lam=2$ and $0.389$ / $0.410$ at $\lam=0.5$. On SCIN, of the $11$ cells in this comparison, only IWCDAN at $\lam=2$ meets the criterion ($0.478$ $[0.464, 0.491]$, $3/5$); DANN and CDAN at $\lam=2$ have upper bounds of $0.532$ and $0.522$, and IWCDAN at $\lam=0.5$ gives $0.536$ $[0.523, 0.550]$.

\paragraph{Full account.} IWDAN reweights the source in the adversarial loss
by estimated target class priors, and how well it works depends on the estimate.
With weights updated online from unlabelled target predictions, as in the original method,
the implied target priors end $0.43$--$0.55$ (total variation; mean $0.515$) from the truth: nevus is
down-weighted from $0.51$ toward $0.23$--$0.28$, against a true $0.10$. IWDAN then keeps leakage at the DANN level ($0.642$ vs $0.634$) and recovers $32\%$ of the lost AUROC on
\texttt{\detokenize{pad_heldout}} ($0.513$) and $45\%$ on Fitzpatrick17k ($0.508$), while MED-NODE
($0.350$) and SD-198 ($0.488$) stay at or below chance. Each percentage is the five-seed mean AUROC under IWDAN minus that under DANN, divided by the drop in the five-seed mean from $\lam=0$ to DANN. At $\lam=0.5$ the online priors are closer to the truth (total variation $0.38$--$0.47$,
mean $0.428$) and the same method recovers more: $0.667$ on \texttt{\detokenize{pad_heldout}} and $0.633$ on Fitzpatrick17k ($66\%$ and $76\%$ of
the gap), at leakage $0.665$ against $0.628$ for DANN, and SD-198 recovers to $0.607$ ($70\%$);
MED-NODE improves from $0.310$ to $0.447$ but stays inverted. Unlike the variants with known
priors, this costs no in-distribution accuracy ($0.482$ against $0.483$). \emph{EM} estimation~\cite{saerens2002} failed as implemented, including after a bug fix:
in two of five seeds it placed mass on DF and VASC, which are absent from PAD, so its results
are not used in any comparison. With priors from \emph{$50$ labelled target images} (total variation
$0.10$--$0.14$), detection on the unseen domains returns to the level obtained with the true
priors (Fitzpatrick17k $0.741$ vs $0.717$, SD-198 $0.734$ vs $0.693$, MED-NODE $0.606$ vs $0.563$;
\texttt{\detokenize{pad_heldout}} $0.619$ vs $0.647$), and within-class leakage is lower than under DANN
($0.58$ vs $0.62$). This is a promising but post hoc mitigation: neither the 50-label nor the true-prior
variant meets our leakage criterion, because unweighted leakage rises ($0.81$ and $0.78$
against $0.63$), and both cost in-distribution balanced accuracy ($0.39$--$0.40$, against
$0.48$ both under DANN and before adaptation). Read descriptively, detection improves as the prior error falls ($0.52$:
partial; $0.10$--$0.14$: close to the true-prior level; $0$: true priors), but a rank-correlation test
across estimators did not support this (Spearman $-0.33$, $[-0.80, +0.28]$), with EM
contributing invalid priors. As a diagnostic, black-box shift estimates computed on the final checkpoints were further
from the truth ($0.65$--$0.76$): their assumption of unchanged class-conditional predictions
fails across these domains, with target BCC and AK images predicted as MEL or NV.

\FloatBarrier
\section{Sign reversal and scoring-side variants}
\label{app:flip}

Reversing the Mahalanobis score, with the direction chosen on \texttt{\detokenize{pad_heldout}} at $\lam=2$,
turns each AUROC into one minus its value. At the last checkpoint this gives $0.175$ at $\lam=0$ and
$0.56$--$0.65$ on \texttt{\detokenize{pad_heldout}} and Fitzpatrick17k at $\lam\ge0.5$ (Table~\ref{tab:dial}).
The values below are from the best-validation checkpoint: $0.192$ at $\lam=0$ and $0.546$--$0.625$ on the
same two sets at $\lam\ge0.5$; on MED-NODE it reaches $0.69$--$0.71$; false-positive rates at $95\%$
true-positive rate stay at $0.84$--$0.98$ across datasets. Relative
Mahalanobis at $\lam=2$: Fitzpatrick17k $0.443$, MED-NODE $0.376$, SD-198 $0.427$,
\texttt{\detokenize{pad_heldout}} $0.439$; per-class standardised Mahalanobis: $0.478$, $0.340$, $0.447$,
$0.424$.

\paragraph{Discussion.} Reversing the score only helps if one already knows that the model is inverted. At $\lam=0$
it would break a working monitor, and at $\lam\ge0.5$ most OOD images are still accepted at a
$95\%$ ID-acceptance threshold. Relative Mahalanobis, which is less sensitive to class
structure, also stays below chance. Among the variants we tried, only changes during training,
through the class priors used by the adversary, improved detection.

\FloatBarrier
\section{Second backbone: dual-encoder DINOv2-S/14}
\label{app:dino}

Same split, recipe and last-checkpoint rule as Table~\ref{tab:dial}; five seeds; mean $\pm$ s.d.
Columns after ID bal.\ acc are Mahalanobis AUROC.

\begin{table}[h]
\centering
\caption{Dual-encoder DINOv2-S/14, ERM with the same backbone, and a single-encoder DANN with DINOv2-S/14 at
$\lam=2$ (five seeds each). Leakage: linear probe on ISIC test against all of PAD, the probe of Table~\ref{tab:shift};
scored against \texttt{\detokenize{pad_heldout}} only, the single-encoder model reads $0.82$, still above the invariance
threshold ($0.60$), so it does not test the inversion. Mahalanobis AUROC on the other unseen datasets: Table~\ref{tab:dino-b}. Bold: inversion criterion met.}
\label{tab:dino}
\begin{tabular}{lrcccc}
\toprule
model & $\lam$ & leakage & ID bal.\ acc & \texttt{\detokenize{pad_heldout}} & Fitzpatrick17k \\
\midrule
ERM DINOv2 & 0 & $0.983\pm0.002$ & $0.565\pm0.015$ & $0.591\pm0.060$ & $0.704\pm0.059$ \\
dual DINOv2 & 0 & $0.947\pm0.007$ & $0.470\pm0.015$ & $0.831\pm0.029$ & $0.778\pm0.016$ \\
dual DINOv2 & 2 & $0.576\pm0.034$ & $0.462\pm0.022$ & $\mathbf{0.448\pm0.045}$ & $\mathbf{0.472\pm0.067}$ \\
single DINOv2 & 2 & $0.884\pm0.019$ & $0.555\pm0.023$ & $0.546\pm0.033$ & $0.476\pm0.069$ \\
\bottomrule
\end{tabular}
\end{table}

\begin{table}[h]
\centering
\caption{MED-NODE, SD-198 and SCIN for the models of Table~\ref{tab:dino}: Mahalanobis AUROC, mean $\pm$ s.d. Bold: inversion criterion met.}
\label{tab:dino-b}
\begin{tabular}{lrccc}
\toprule
model & $\lam$ & MED-NODE & SD-198 & SCIN \\
\midrule
ERM DINOv2 & 0 & $\mathbf{0.452\pm0.033}$ & $0.702\pm0.053$ & $0.781\pm0.074$ \\
dual DINOv2 & 0 & $0.580\pm0.030$ & $0.790\pm0.005$ & $0.716\pm0.041$ \\
dual DINOv2 & 2 & $\mathbf{0.363\pm0.045}$ & $\mathbf{0.461\pm0.066}$ & $0.551\pm0.064$ \\
single DINOv2 & 2 & $0.348\pm0.047$ & $0.489\pm0.065$ & $0.539\pm0.056$ \\
\bottomrule
\end{tabular}
\end{table}

\FloatBarrier
\section{Size of the adversary's smartphone set}
\label{app:padadv}

We subsampled \texttt{\detokenize{pad_adv}} to $25\%$ and $50\%$ (three seeds each; \texttt{\detokenize{pad_heldout}} unchanged)
as a sensitivity analysis. As \texttt{\detokenize{pad_adv}} gets smaller, AUROC on \texttt{\detokenize{pad_heldout}} at $\lam=2$ moves
toward $0.5$ ($0.381$, $0.415$ and $0.479$ at $100\%$, $50\%$ and $25\%$). Leakage is higher only at $25\%$
($0.632$ against $0.575$ and $0.585$), so at that size the two factors cannot be separated. At $25\%$ the
inversion criterion is not met with three seeds. Fitzpatrick17k stays inverted in every setting.
This is not evidence of a dose-response relation.

\begin{table}[h]
\centering
\caption{\texttt{\detokenize{pad_adv}} size: $25\%$ ($407$ images) and $50\%$ ($802$), three seeds each, and all of it (the five-seed runs of
Table~\ref{tab:dial}). Leakage: linear probe on ISIC test against all of PAD, the probe of Table~\ref{tab:shift}, so the $100\%$ rows differ
from the held-out leakage in Table~\ref{tab:dial}. Mahalanobis AUROC, mean $\pm$ s.d. Bold: inversion criterion met on
\texttt{\detokenize{pad_heldout}}.}
\label{tab:padadv}
\begin{tabular}{lrcccc}
\toprule
\texttt{\detokenize{pad_adv}} & $\lam$ & leakage & ID bal.\ acc & \texttt{\detokenize{pad_heldout}} & Fitzpatrick17k \\
\midrule
$25\%$ ($407$) & 0 & $0.898\pm0.032$ & $0.472\pm0.019$ & $0.819\pm0.022$ & $0.724\pm0.043$ \\
$25\%$ & 2 & $0.632\pm0.007$ & $0.477\pm0.002$ & $0.479\pm0.013$ & $0.407\pm0.011$ \\
$50\%$ ($802$) & 0 & $0.912\pm0.030$ & $0.482\pm0.010$ & $0.832\pm0.010$ & $0.713\pm0.026$ \\
$50\%$ & 2 & $0.575\pm0.030$ & $0.459\pm0.022$ & $\mathbf{0.415\pm0.043}$ & $0.397\pm0.069$ \\
$100\%$ (all) & 0 & $0.927\pm0.020$ & $0.481\pm0.016$ & $0.825\pm0.022$ & $0.712\pm0.013$ \\
$100\%$ & 2 & $0.585\pm0.040$ & $0.472\pm0.018$ & $\mathbf{0.381\pm0.023}$ & $0.405\pm0.031$ \\
\bottomrule
\end{tabular}
\end{table}

\FloatBarrier
\section{Clinical consequence}
\label{app:clinical}

Threshold: $95\%$ acceptance of ISIC validation images, set per model. Label map:
Fitzpatrick17k melanoma, basal cell carcinoma, squamous cell carcinoma and actinic keratosis
to MEL, BCC, SCC, AK; SD-198 \texttt{\detokenize{Malignant_Melanoma}} and \texttt{\detokenize{Lentigo_Maligna_Melanoma}} to MEL,
\texttt{\detokenize{Basal_Cell_Carcinoma}} to BCC, Bowen's disease and Keratoacanthoma to SCC, and
\texttt{\detokenize{Actinic_solar_Damage}} (actinic keratosis) to AK; other SD-198 classes are excluded.
\texttt{\detokenize{pad_heldout}} has nine melanomas and is not used.

\textbf{FPR@95TPR on \texttt{\detokenize{pad_heldout}}.} As an evaluation read-out only, the threshold here is the $95$th percentile of ISIC
test scores (Mahalanobis, last checkpoint, five seeds). The share of \texttt{\detokenize{pad_heldout}} images accepted
as ID is $0.911\pm0.060$ (CI $[0.882, 0.940]$) at $\lam=0$ and $0.961\pm0.007$
(CI $[0.951, 0.970]$) at $\lam=2$. The detector is weak even before adaptation. After
adaptation it flags $0.039$ of these images, fewer than the $5\%$ of in-distribution images it
flags by construction. The monitoring threshold of Table~\ref{tab:clinical} uses validation images only.

\begin{table}[h]
\centering
\caption{Malignant images from unseen datasets (main recipe, last checkpoint, five seeds;
bootstrap $95\%$ intervals below each value): share accepted by the monitor at the $95\%$ threshold on ISIC validation
scores, and share predicted NV with confidence above $0.9$.}
\label{tab:clinical}
\begin{tabular}{lrcccc}
\toprule
& & \multicolumn{2}{c}{accepted} & \multicolumn{2}{c}{predicted NV, conf.\ $>0.9$} \\
\cmidrule(lr){3-4}\cmidrule(lr){5-6}
class & $n$ & $\lam=0$ & $\lam=2$ & $\lam=0$ & $\lam=2$ \\
\midrule
\multicolumn{6}{l}{Fitzpatrick17k} \\
MEL & 83 & 0.961 & 0.990 & 0.125 & 0.511 \\
 & & [0.938, 0.981] & [0.978, 1.000] & [0.075, 0.176] & [0.414, 0.610] \\
BCC & 257 & 0.932 & 0.985 & 0.068 & 0.742 \\
 & & [0.915, 0.948] & [0.977, 0.992] & [0.047, 0.092] & [0.702, 0.781] \\
SCC & 212 & 0.896 & 0.946 & 0.069 & 0.498 \\
 & & [0.870, 0.921] & [0.925, 0.965] & [0.048, 0.093] & [0.446, 0.551] \\
AK & 24 & 0.958 & 1.000 & 0.092 & 0.725 \\
 & & [0.925, 0.992] & [1.000, 1.000] & [0.033, 0.167] & [0.583, 0.858] \\
\midrule
\multicolumn{6}{l}{SD-198} \\
MEL & 113 & 0.963 & 0.979 & 0.129 & 0.814 \\
 & & [0.940, 0.981] & [0.958, 0.996] & [0.088, 0.172] & [0.759, 0.865] \\
BCC & 60 & 0.933 & 0.983 & 0.043 & 0.857 \\
 & & [0.903, 0.960] & [0.967, 0.997] & [0.013, 0.077] & [0.793, 0.913] \\
SCC & 119 & 0.921 & 0.976 & 0.089 & 0.721 \\
 & & [0.887, 0.950] & [0.958, 0.992] & [0.061, 0.121] & [0.659, 0.778] \\
AK & 60 & 0.950 & 0.997 & 0.033 & 0.867 \\
 & & [0.927, 0.973] & [0.990, 1.000] & [0.013, 0.053] & [0.813, 0.917] \\
\bottomrule
\end{tabular}
\end{table}

\FloatBarrier
\section{Negative results}
\label{app:negative}

\textbf{Warning signals.} Thresholds set at the $95$th percentile of each statistic over
$\lam=0$ runs. A centroid-collapse statistic computed on in-distribution data only did not
track inversion (sensitivity $0.15$--$0.38$; Spearman with \texttt{\detokenize{pad_heldout}} AUROC $0.03$
and $-0.14$ for the validation and test versions, over $64$ runs). The share
of unlabelled deployment images predicted as the majority class tracked it (Spearman $-0.77$ $[-0.85, -0.63]$ against
\texttt{\detokenize{pad_heldout}} AUROC and $-0.75$ $[-0.85, -0.57]$ against Fitzpatrick17k AUROC over $64$ runs; sensitivity $1.00$, specificity $0.75$ on twelve non-inverting runs with
$\lam>0$ under the Fitzpatrick17k label, $0.33$ on six under the \texttt{\detokenize{pad_heldout}} label).
\textbf{Toy model.} Two-domain Gaussian mixtures with a majority class at $50\%$ in the source
and a label-shift level from $0$ to $1$, with a small encoder and gradient reversal, produced
no inversion at any setting (Mahalanobis AUROC $0.57$--$0.66$); leakage in the toy stayed
near $0.5$--$0.58$, so it may not reproduce the conditions of the real data.

\FloatBarrier
\section{Single-encoder invariance screen}
\label{app:r8}

Each
configuration was trained once (seed $42$) on the lesion-disjoint split and evaluated at the last checkpoint, and only held-out
leakage and in-distribution balanced accuracy were computed; no OOD score was seen at this
stage. A run passed the screening gate if held-out leakage was at most $0.60$, in-distribution test balanced
accuracy was at least ERM minus $0.05$ ($0.508$ for EfficientNet-B3, $0.515$ for DINOv2-S/14; a looser gate than
the $0.03$ competence margin, used only to screen single runs),
and the run was not degraded (balanced accuracy below $0.25$). The gradient-reversal
configurations extend those already tried for the lesion-disjoint split: $\lam$ up to $16$ with the
Ganin schedule, a fixed $\lam$ from the first step, and a depth-3 head with $k$ adversary steps
per encoder step. MK-MMD and CORAL were applied at weights $3$, $10$ and $30$ on the feature seen
by the domain head. The screen used $18.95$ GPU-hours (Table~\ref{tab:r8}).

\begin{table}[h]
\centering
\caption{Single-encoder screen (seed $42$). Held-out leakage: the linear probe of Table~\ref{tab:dial}, trained and scored
on held-out images; range over runs, and number of runs that passed. The passing run did not hold over five seeds.}
\label{tab:r8}
\begin{tabular}{llccc}
\toprule
backbone & objective & runs & held-out leakage & passed \\
\midrule
EfficientNet-B3 & gradient reversal & 6 & 0.685--0.727 & 0 \\
EfficientNet-B3 & MK-MMD & 3 & 0.810--0.894 & 0 \\
EfficientNet-B3 & CORAL & 3 & 0.981--0.993 & 0 \\
DINOv2-S/14 & gradient reversal & 9 & 0.772--0.930 & 0 \\
DINOv2-S/14 & MK-MMD & 3 & 0.600--0.665 & 1 \\
DINOv2-S/14 & CORAL & 3 & 0.616--0.990 & 0 \\
\bottomrule
\end{tabular}
\end{table}

For DINOv2-S/14, CORAL at weights $10$ and $30$ reached leakage $0.650$ and $0.616$ only with a
degraded classifier (balanced accuracy $0.125$). The single passing run was MK-MMD at weight $30$
(leakage $0.600$, balanced accuracy $0.555$). Because no gradient-reversal run passed, the
selection rule took this run forward, so the five-seed follow-up tests feature alignment in
general and says nothing direct about DANN. Over five seeds its held-out leakage (the probe of Table~\ref{tab:r8}) was $0.604\pm0.018$, above
the $0.60$ gate, while the gap to ERM in balanced accuracy was $0.018$ ($0.565$ against $0.547$),
within the $0.03$ competence margin used for multi-seed results. The detection test therefore did not take
place. For completeness, the five-seed means were: leakage on the probe of Table~\ref{tab:shift} (ISIC test against
all of PAD) $0.691\pm0.030$ (ERM $0.983\pm0.002$), Mahalanobis AUROC on \texttt{\detokenize{pad_heldout}} $0.540\pm0.017$ (ERM
$0.591\pm0.060$) and on Fitzpatrick17k $0.519\pm0.028$ (ERM $0.704\pm0.059$). These numbers are
descriptive and do not test the hypothesis. The follow-up used $3.64$ GPU-hours.

\FloatBarrier
\section{Experiments that did not take place}
\label{app:external}

\textbf{Camelyon17 by hospital.} In the domain-adversarial runs with hospital-disjoint
held-out slides, the selected checkpoints were all from the warm-up epoch before gradient
reversal took effect (15 of 15 runs), so these runs do not test the hypothesis. In runs
whose selected checkpoint followed the warm-up (epochs 6--10), the hospital probe fell by at
most $0.044$ with in-distribution accuracy $\ge0.99$, and at $\lam=300$ the probe fell by
$0.081$ while out-of-domain accuracy dropped from $0.91$ to $0.70$. In no setting did DANN
remove hospital information while preserving the classifier. \textbf{Chest radiographs.} With
NIH ChestX-ray14 and pediatric radiographs as the aligned domains, Mahalanobis AUROC on
Shenzhen was $0.522$ before any adaptation, below our headroom requirement, so we stopped
before training adversarial models.

\FloatBarrier
\section{Other lesion-disjoint splits}
\label{app:splits}

Table~\ref{tab:splits} repeats the main comparison ($\lam = 0$ vs.\ $\lam = 2$) on three further lesion-disjoint ISIC splits, built with split seeds 7, 123 and 2027.

\begin{table}[h]
\centering
\caption{Three further lesion-disjoint ISIC splits (main recipe, last checkpoint, three seeds
each). ID and leakage: mean $\pm$ s.d.; AUROC: seed mean with pooled $95\%$ interval (lesion groups
rebuilt per split; patient, cluster, case (SCIN) or image resampling as in the main tables). No run met the degraded-model criterion. At $\lam=2$
every pooled interval on \texttt{\detokenize{pad_heldout}}, Fitzpatrick17k, MED-NODE and SD-198 lies below $0.5$, and so does each seed's interval in those cells; on SCIN no split meets the criterion ($1/3$ seeds). Leakage: linear
probe on held-out images. MED-NODE, SD-198 and SCIN: Table~\ref{tab:splits-b}.}
\label{tab:splits}
\begin{tabular}{rrcccc}
\toprule
split & $\lam$ & ID bal.\ acc & leakage & \texttt{\detokenize{pad_heldout}} & Fitzpatrick17k \\
\midrule
7 & 0 & $0.443\pm0.008$ & $0.845\pm0.034$ & $0.835$ $[0.820, 0.848]$ & $0.713$ $[0.699, 0.726]$ \\
7 & 2 & $0.440\pm0.008$ & $0.509\pm0.007$ & $0.406$ $[0.383, 0.430]$ & $0.344$ $[0.330, 0.358]$ \\
123 & 0 & $0.449\pm0.011$ & $0.840\pm0.028$ & $0.822$ $[0.807, 0.835]$ & $0.739$ $[0.725, 0.751]$ \\
123 & 2 & $0.452\pm0.025$ & $0.512\pm0.010$ & $0.431$ $[0.407, 0.454]$ & $0.408$ $[0.395, 0.422]$ \\
2027 & 0 & $0.460\pm0.023$ & $0.831\pm0.039$ & $0.827$ $[0.813, 0.841]$ & $0.715$ $[0.701, 0.729]$ \\
2027 & 2 & $0.482\pm0.007$ & $0.514\pm0.014$ & $0.393$ $[0.369, 0.415]$ & $0.376$ $[0.362, 0.390]$ \\
\bottomrule
\end{tabular}
\end{table}

\begin{table}[h]
\centering
\caption{MED-NODE, SD-198 and SCIN for the splits of Table~\ref{tab:splits} (seed mean, pooled $95\%$ interval).}
\label{tab:splits-b}
\begin{tabular}{rrccc}
\toprule
split & $\lam$ & MED-NODE & SD-198 & SCIN \\
\midrule
7 & 0 & $0.491$ $[0.457, 0.525]$ & $0.724$ $[0.712, 0.737]$ & $0.733$ $[0.720, 0.745]$ \\
7 & 2 & $0.245$ $[0.220, 0.271]$ & $0.338$ $[0.327, 0.349]$ & $0.498$ $[0.486, 0.511]$ \\
123 & 0 & $0.569$ $[0.535, 0.600]$ & $0.745$ $[0.733, 0.757]$ & $0.700$ $[0.686, 0.712]$ \\
123 & 2 & $0.324$ $[0.294, 0.354]$ & $0.392$ $[0.380, 0.404]$ & $0.508$ $[0.494, 0.521]$ \\
2027 & 0 & $0.544$ $[0.512, 0.575]$ & $0.706$ $[0.693, 0.720]$ & $0.734$ $[0.721, 0.746]$ \\
2027 & 2 & $0.357$ $[0.326, 0.385]$ & $0.348$ $[0.337, 0.360]$ & $0.541$ $[0.529, 0.554]$ \\
\bottomrule
\end{tabular}
\end{table}

MED-NODE drops from $0.49$--$0.57$ at $\lam=0$ to $0.24$--$0.36$ at $\lam=2$; in one split it is already at chance
before adaptation.

\FloatBarrier
\section{Image-level split (lesion leakage; for reference only)}
\label{app:imagelevel}

The following results use the image-level ISIC split common in published work, in which
many test images share a lesion with training (Section~\ref{sec:data}). They overstate in-distribution accuracy
by about $0.20$ and must not be compared with the main tables; we include them because earlier
versions of this analysis used them.

\begin{table}[h]
\centering
\caption{Image-level split (lesion leakage), best-validation checkpoint; leakage is the probe of earlier work. With the two
non-adversarial controls. Five seeds at $\lam \in \{0, 0.25, 1, 2, 8\}$, three at
$\lam \in \{0.5, 4\}$. Detection results: Table~\ref{tab:imagelevel-b}. $^\dagger$For the controls, leakage is the plain accuracy of the
earlier domain probe (majority rate $0.688$), not balanced accuracy, so it is not comparable with the rows above;
ResNet-50 leakage and ID ECE are means over three of its five seeds.}
\label{tab:imagelevel}
\begin{tabular}{lccccc}
\toprule
$\lam$ & $n$ & leakage $\downarrow$ & ID bal.\ acc $\uparrow$ & ID ECE & OOD ECE \\
\midrule
0 & 5 & 0.915\,$\pm$\,0.021 & 0.692 & 0.107 & 0.247 \\
0.25 & 5 & 0.571\,$\pm$\,0.027 & 0.692 & 0.100 & 0.694 \\
0.5 & 3 & 0.555\,$\pm$\,0.029 & 0.701 & 0.096 & 0.724 \\
1 & 5 & 0.591\,$\pm$\,0.035 & 0.695 & 0.097 & 0.735 \\
2 & 5 & 0.584\,$\pm$\,0.027 & 0.707 & 0.099 & 0.746 \\
4 & 3 & 0.548\,$\pm$\,0.035 & 0.686 & 0.100 & 0.726 \\
8 & 5 & 0.625\,$\pm$\,0.045 & 0.679 & 0.099 & 0.713 \\
\midrule
EffNet-B3 control & 5 & 0.802\,$\pm$\,0.020$^\dagger$ & 0.683 & 0.096 & --- \\
ResNet-50 baseline & 5 & 0.979\,$\pm$\,0.001$^\dagger$ & 0.655 & 0.101 & --- \\
\bottomrule
\end{tabular}
\end{table}

\begin{table}[h]
\centering
\caption{Image-level split: Mahalanobis AUROC on \texttt{\detokenize{pad_heldout}} (OOD) and Fitzpatrick17k, and cross-domain balanced
accuracy on \texttt{\detokenize{pad_heldout}} (X-dom), for the runs of Table~\ref{tab:imagelevel}. The ResNet-50 Fitzpatrick17k value ($0.994$)
is Mahalanobis on the raw ResNet-50 backbone features (five seeds, $0.993$--$0.996$), not on a projected latent, and is not comparable with the other rows.
$^\ddagger$For the controls, OOD AUROC is on all of PAD-UFES-20 ($2{,}298$ images), not on \texttt{\detokenize{pad_heldout}}.}
\label{tab:imagelevel-b}
\begin{tabular}{lccc}
\toprule
$\lam$ & OOD AUROC & Fitz.\ AUROC & X-dom bal.\ acc \\
\midrule
0 & 0.843\,$\pm$\,0.023 & 0.764\,$\pm$\,0.038 & 0.291\,$\pm$\,0.016 \\
0.25 & 0.509\,$\pm$\,0.023 & 0.460\,$\pm$\,0.057 & 0.295\,$\pm$\,0.028 \\
0.5 & 0.465\,$\pm$\,0.015 & 0.449\,$\pm$\,0.025 & \xdomHalf \\
1 & 0.457\,$\pm$\,0.026 & 0.414\,$\pm$\,0.086 & \xdomOne \\
2 & 0.427\,$\pm$\,0.025 & 0.391\,$\pm$\,0.068 & 0.249\,$\pm$\,0.030 \\
4 & 0.455\,$\pm$\,0.039 & 0.431\,$\pm$\,0.036 & \xdomFour \\
8 & 0.494\,$\pm$\,0.027 & 0.474\,$\pm$\,0.060 & \xdomEight \\
\midrule
EffNet-B3 control & 0.726\,$\pm$\,0.021$^\ddagger$ & 0.649\,$\pm$\,0.032 & \xdomEffb \\
ResNet-50 baseline & 0.868\,$\pm$\,0.021$^\ddagger$ & 0.994\,$\pm$\,0.001 & 0.391\,$\pm$\,0.028 \\
\bottomrule
\end{tabular}
\end{table}

\FloatBarrier
\section{Measurement details}
\label{app:measure}

\paragraph{Inversion.} We call a cell inverted when the cluster-bootstrap $95\%$ CI of the
seed-mean Mahalanobis AUROC lies below $0.5$ and at least three seeds' own intervals do
(all three in cells with three seeds). Bootstrap draws ($2{,}000$) resample ISIC test by lesion and OOD sets by
patient (\texttt{\detokenize{pad_heldout}}), near-duplicate cluster (Fitzpatrick17k) or case (SCIN);
MED-NODE and SD-198 carry no patient identifiers and are resampled by image, so their
intervals may be too narrow. In Table~\ref{tab:unseen} SD-198 is instead resampled by near-duplicate
cluster ($6{,}016$ clusters); no interval or verdict changes. Runs with in-distribution
balanced accuracy below $0.25$ are excluded as degraded and reported.

\paragraph{Domain leakage.} Balanced accuracy (chance $0.5$) of a logistic probe for the
source dataset on frozen $z_\ell^{\mathrm{norm}}$. The probe used in earlier work scores
ISIC test against all of PAD, including images the adversary trained on. We therefore also
report probes on held-out images only (linear, one-hidden-layer MLP, $k$-NN), a
class-balanced probe that reweights both domains to a common class mix, and a within-class
probe averaged over classes.

The best-validation checkpoint gives the same picture as the last checkpoint from $\lam=0.5$
on, but at $\lam=0.25$ it selects an earlier epoch and the inversion is not yet visible
($0.525$, seed s.d.\ $0.121$; an observation made after the sweep).

\FloatBarrier
\section{Additional checks: label space, monitor features, BCN$\to$HAM}
\label{app:r11}

Mahalanobis AUROC, five seeds unless stated, inversion criterion as in the main text.

\textbf{Label space.} Fitzpatrick17k and SD-198 images were split by whether the condition maps
to an ISIC class (in: $586$ and $525$; out: $3{,}241$ and $5{,}950$; ambiguous: $60$ and $109$).
At $\lam=0$ in/out AUROC is $0.755$/$0.706$ (Fitzpatrick17k) and $0.723$/$0.708$ (SD-198). At
$\lam=2$ it is $0.341$ $[0.322, 0.362]$/$0.417$ $[0.403, 0.431]$ and $0.302$ $[0.283, 0.323]$/$0.382$
$[0.368, 0.395]$; both parts meet the criterion in $5/5$ seeds on both datasets. The in-label part
inverts more strongly (paired in$-$out $-0.075$ and $-0.079$).

\textbf{Monitor features.} M1 is the dual latent; M2 an ERM EfficientNet-B3 with the same seed;
M3 a frozen ImageNet EfficientNet-B3 (one feature bank, independent of $\lam$). At $\lam=2$, M1
meets the criterion on \texttt{\detokenize{pad_heldout}}, Fitzpatrick17k, MED-NODE and SD-198 ($0.381$, $0.405$,
$0.288$, $0.376$). M2 meets it on none ($0.708$, $0.802$, $0.518$, $0.785$), nor does M3 ($0.792$,
$0.953$, $0.740$, $0.943$). Of melanomas the $\lam=2$ classifier calls nevus with confidence above
$0.9$, M1 flags $0.000$ (Fitzpatrick17k) and $0.002$ (SD-198) at $95\%$ TPR, M2 $0.046$ and $0.037$,
M3 $0.382$ and $0.335$.

\textbf{BCN$\to$HAM with DANN.} Total variation of class priors between BCN training and HAM
adversary images is $0.361$. At $\lam=2$ with full label shift, ID balanced accuracy is
$0.366\pm0.017$ and leakage $0.599\pm0.041$; no labelled unseen dataset (Fitzpatrick17k, MED-NODE,
SD-198) meets the criterion at shift $100\%$ or $0\%$. HAM-heldout meets it but is the aligned
domain and is not counted.

\FloatBarrier
\section{Limitations in detail}
\label{app:limits}

\textbf{Scope.} The inversion is shown in dermatology only, and its spread to unseen domains
is shown for gradient reversal; multi-kernel MMD inverts detection on the target domain but
only collapses it on the unseen datasets. We attempted two other
modalities and neither experiment took place: on Camelyon17 no adversarial setting we tried
removed hospital information while preserving the classifier, and on chest radiographs the
detector was near chance on the OOD set before any adaptation (AUROC $0.522$), so there was
nothing to invert. \textbf{Architecture.} The main results use a dual-encoder model; the A4
recipe changes the latent size and loss, but a plain single-encoder DANN collapses detection
to chance without inverting, and whether deeper invariance would invert it is untested: with a stronger adversary
(warm-up, higher adversary learning rate, deeper head) its held-out leakage stayed at
$0.70$, above our invariance target of $0.55$, and detection stayed low without inverting (three-seed means $0.52$ on
\texttt{\detokenize{pad_heldout}}, $0.62$ on Fitzpatrick17k). Without label shift, raising $\lam$ to $8$ brought held-out leakage to chance in only one
of five runs; in that run detection on the unseen datasets did not invert, which is consistent
with label shift being necessary but rests on a single model. A single-encoder DANN with DINOv2-S/14 at $\lam=2$ (five seeds) also stayed above our invariance
threshold of $0.60$ (leakage $0.884\pm0.019$ on the probe of Table~\ref{tab:shift}, $0.82$ against \texttt{\detokenize{pad_heldout}} only; ID $0.555\pm0.023$, \texttt{\detokenize{pad_heldout}}
$0.546\pm0.033$, Fitzpatrick17k $0.476\pm0.069$), so the test did not take place for this model either (Table~\ref{tab:dino}). The screen in
Appendix~\ref{app:r8} did not change this: no gradient-reversal configuration passed, and the
only passing alignment run did not stay below $0.60$ over five seeds.
\textbf{Competence.} Paired differences $\lam=2$ minus $\lam=0$ (per seed, last checkpoint; seed bootstrap,
$2{,}000$ resamples): for EfficientNet-B3, in-distribution balanced accuracy $-0.009$ $[-0.026, +0.006]$,
Mahalanobis AUROC on \texttt{\detokenize{pad_heldout}} $-0.444$ $[-0.465, -0.417]$ and on Fitzpatrick17k $-0.307$
$[-0.334, -0.275]$; for DINOv2-S, balanced accuracy $-0.008$ $[-0.014, -0.002]$, \texttt{\detokenize{pad_heldout}}
$-0.383$ $[-0.428, -0.329]$, Fitzpatrick17k $-0.306$ $[-0.361,$ $-0.244]$, MED-NODE $-0.218$
$[-0.253, -0.183]$ and SD-198 $-0.329$ $[-0.372, -0.270]$. A bootstrap over five seeds is coarse. These
differences show that the adversary inverts detection at matched accuracy, but the inversion may still
require a weak model together with the adversary.
In-distribution balanced accuracy is $0.04$--$0.08$
below a standard ERM on the same lesion-disjoint split, and $0.095$ below ERM for the DINOv2-S/14 model, so no dual-encoder model meets our competence margin of ERM minus
$0.03$ ($0.528$ for EfficientNet-B3), the main one included.
To check whether the backbone learning rate caused this gap, we selected it on validation (seed $42$):
validation balanced accuracy at $\times0.1$, $\times0.3$ and $\times1.0$ was $0.444$, $0.402$ and $0.236$
for the dual model at $\lam=0$ and $0.516$, $0.504$ and $0.418$ for ERM. Both chose $\times0.1$, the setting
already used, so the gap is not due to the learning rate. An 80-epoch schedule did not close it either: of two
dual recipes at $\lam=0$ (two seeds each), the one selected on validation (A7) reached $0.522$ on the test set,
below ERM minus $0.03$ ($0.528$); ERM at 80 epochs reached $0.557$. \textbf{Statistics.} MED-NODE and
SD-198 carry no patient identifiers and are resampled by image (SD-198 by near-duplicate cluster in
Table~\ref{tab:unseen}), so their intervals may be too narrow; SCIN is used only as an OOD set because almost none of it maps to the ISIC classes.
The five OOD scores are functions of one latent and are not independent evidence.
\textbf{Mechanism.} A two-domain Gaussian toy model with label shift did not reproduce the
inversion, so the conditions we identify may not be sufficient in general.
\textbf{BCN$\to$HAM.} A DANN trained from BCN against HAM did not reproduce the inversion on
the labelled unseen datasets, so the effect is shown for one source--target pair only. That model was weak
(in-distribution balanced accuracy $0.366$) and only just met the screening gate ($0.599$). \textbf{Warning
signals.} No statistic computed on in-distribution data alone flagged the inverted runs; the
share of deployment images predicted as the majority class tracked inversion
(Spearman $-0.77$ and $-0.75$ over $64$ runs) but needs unlabelled target data. \textbf{Mitigation.} The few-label
remedy is a post hoc analysis, costs in-distribution accuracy, and did not meet our leakage
criterion. \textbf{Data.} We obtained $3{,}887$ of $16{,}577$ Fitzpatrick17k images. The host refused
the remaining downloads (HTTP 406), so we cannot tell removed images from an unavailable host, and the
subset differs from the full set by Fitzpatrick type (total variation $0.257$; $0.063$ by ISIC-mapped
class). As a robustness check, Mahalanobis AUROC by skin type (types 1--2, 3--4 and 5--6; $n=819$,
$2{,}078$, $837$) is $0.733$, $0.711$ and $0.695$ at $\lam=0$ and $0.423$, $0.390$ and $0.411$ at $\lam=2$;
reweighting to the full type mix gives $0.719$ and $0.415$, and reweighting by type and class gives
$0.714$ and $0.424$. At $\lam=2$ all three groups and both reweighted versions meet the inversion
criterion; the $153$ images of unknown type ($0.479$) do not.

\FloatBarrier

\end{document}